\pdfoutput=1
\documentclass[10pt,letterpaper]{article}
\usepackage[margin=1in]{geometry}
\usepackage[T1]{fontenc}
\usepackage{lmodern}
\usepackage[round,authoryear]{natbib}
\setcitestyle{authoryear,round,citesep={;},aysep={,},yysep={;}}
\date{}
\newcommand{\paperauthors}{\texorpdfstring{Rory Garland\\Independent Researcher\\\texttt{rjg123456@hotmail.com}}{Rory Garland}}
\usepackage{amsmath,array,booktabs,graphicx,hyperref,tikz}
\usetikzlibrary{arrows.meta,positioning}
\newcommand{\papertitle}{Answer likelihood and person-specific recall after a training context change}
\hypersetup{hidelinks,pdftitle={\papertitle},pdfauthor={\paperauthors}}
\title{\papertitle}
\author{\paperauthors}
\newcommand{\LargeCorrect}{1.891}
\newcommand{\LargeDecoy}{1.642}
\newcommand{\LargeMargin}{0.249}
\newcommand{\LargeInterval}{$-0.017$ to $0.516$}
\newcommand{\SizeDeltaMidSmall}{$-0.237$}
\newcommand{\SizeIntervalMidSmall}{$[-0.603,0.128]$}
\newcommand{\SizeJointIntervalMidSmall}{$[-0.720,0.246]$}
\newcommand{\SizeDeltaLargeSmall}{$-0.275$}
\newcommand{\SizeIntervalLargeSmall}{$[-0.542,-0.008]$}
\newcommand{\SizeJointIntervalLargeSmall}{$[-0.628,0.078]$}
\newcommand{\SizeDeltaLargeMid}{$-0.038$}
\newcommand{\SizeIntervalLargeMid}{$[-0.502,0.426]$}
\newcommand{\SizeJointIntervalLargeMid}{$[-0.651,0.575]$}
\newcommand{\RecoveredSmall}{5.4}

\newcommand{\RecoveredMid}{2.0}
\newcommand{\SeedSDMid}{0.39}
\newcommand{\PairsNeededMid}{21}
\newcommand{\RecoveredLarge}{1.4}
\newcommand{\SeedSDLarge}{0.32}
\newcommand{\PairsNeededLarge}{15}
\newcommand{\LostLow}{75}
\newcommand{\LostHigh}{81}
\newcommand{\LostLongLow}{71}
\newcommand{\LostLongHigh}{80}
\newcommand{\ProbePromptTokens}{27}
\newcommand{\ProbeSequenceTokens}{36}
\newcommand{\AnswerTokensLow}{2}
\newcommand{\AnswerTokensHigh}{13}
\newcommand{\AnswerTokensMean}{6.3}
\newcommand{\TargetsPerParameterSmall}{0.35}
\newcommand{\TargetsPerParameterLarge}{0.0042}
\newcommand{\ForkCorrectLow}{0.12}
\newcommand{\ForkCorrectHigh}{0.22}
\newcommand{\EndCorrectLow}{8.8}
\newcommand{\EndCorrectHigh}{13.8}
\newcommand{\PoolBirthplace}{200}
\newcommand{\PoolUniversity}{300}
\newcommand{\PoolMajor}{100}
\newcommand{\PoolEmployer}{260}
\newcommand{\PoolYear}{100}
\newcommand{\NameSyllables}{30}
\newcommand{\NamePool}{700}
\newcommand{\ControlContent}{0.392}
\newcommand{\ControlContentInterval}{$0.309$ to $0.474$}
\newcommand{\ControlLayout}{0.133}
\newcommand{\ControlLayoutInterval}{$0.003$ to $0.262$}
\newcommand{\ControlRewordedContent}{0.126}
\newcommand{\ControlRewordedContentInterval}{$0.056$ to $0.197$}
\newcommand{\ControlRewordedLayout}{0.079}
\newcommand{\ControlRewordedLayoutInterval}{$0.013$ to $0.145$}
\newcommand{\ControlAccuracyContent}{3.0}
\newcommand{\ControlAccuracyContentInterval}{$2.2$ to $3.8$}
\newcommand{\ControlAccuracyLayout}{0.4}
\newcommand{\ControlAccuracyLayoutInterval}{$-1.4$ to $2.2$}

\newcommand{\ControlContentCorrect}{0.793}
\newcommand{\ControlContentDecoy}{0.401}
\newcommand{\ControlLayoutPositive}{six}
\newcommand{\ControlLayoutCorrect}{1.075}
\newcommand{\ControlLayoutDecoy}{0.942}
\newcommand{\ControlTotal}{0.524}
\newcommand{\ControlTotalInterval}{$0.414$ to $0.635$}
\newcommand{\ControlContentShare}{75}
\newcommand{\ControlLayoutCorrectShare}{58}
\newcommand{\ControlFinalLoss}{4.76}
\newcommand{\ControlFinalLossRange}{4.74 to 4.79}
\newcommand{\ControlScores}{61,440}
\newcommand{\ControlMidContent}{0.707}
\newcommand{\ControlMidContentInterval}{$0.431$ to $0.983$}
\newcommand{\ControlMidLayout}{$-0.420$}
\newcommand{\ControlMidLayoutInterval}{$-0.709$ to $-0.131$}
\newcommand{\ControlMidRewordedContent}{0.223}
\newcommand{\ControlMidRewordedContentInterval}{$0.137$ to $0.309$}
\newcommand{\ControlMidRewordedLayout}{0.002}
\newcommand{\ControlMidRewordedLayoutInterval}{$-0.144$ to $0.147$}
\newcommand{\ControlMidAccuracyContent}{2.3}
\newcommand{\ControlMidAccuracyContentInterval}{$0.4$ to $4.2$}
\newcommand{\ControlMidAccuracyLayout}{0.4}
\newcommand{\ControlMidAccuracyLayoutInterval}{$-1.7$ to $2.5$}

\newcommand{\ControlMidContentCorrect}{1.124}
\newcommand{\ControlMidContentDecoy}{0.417}
\newcommand{\ControlMidLayoutPositive}{one}
\newcommand{\ControlMidLayoutCorrect}{0.675}
\newcommand{\ControlMidLayoutDecoy}{1.095}
\newcommand{\ControlMidTotal}{0.287}
\newcommand{\ControlMidTotalInterval}{$-0.037$ to $0.612$}
\newcommand{\ControlMidLayoutDrop}{0.420}

\newcommand{\ControlMidFinalLoss}{4.61}
\newcommand{\ControlMidFinalLossRange}{4.59 to 4.64}

\newcommand{\GroupedEndpointDifference}{$9.6\times10^{-5}$}
\newcommand{\GroupedMarginDifference}{$1.6\times10^{-6}$}
\newcommand{\GroupedLossDifference}{$6.0\times10^{-7}$}
\newcommand{\ControlLargeContent}{0.309}
\newcommand{\ControlLargeContentInterval}{$0.051$ to $0.567$}
\newcommand{\ControlLargeLayout}{$-0.059$}
\newcommand{\ControlLargeLayoutInterval}{$-0.308$ to $0.189$}
\newcommand{\ControlLargeRewordedContent}{0.211}
\newcommand{\ControlLargeRewordedContentInterval}{$0.104$ to $0.319$}
\newcommand{\ControlLargeRewordedLayout}{$-0.034$}
\newcommand{\ControlLargeRewordedLayoutInterval}{$-0.148$ to $0.081$}
\newcommand{\ControlLargeAccuracyContent}{0.8}
\newcommand{\ControlLargeAccuracyContentInterval}{$-1.5$ to $3.1$}
\newcommand{\ControlLargeAccuracyLayout}{0.5}
\newcommand{\ControlLargeAccuracyLayoutInterval}{$-2.5$ to $3.4$}
\newcommand{\ControlLargeRewordedAccuracyContent}{1.6}
\newcommand{\ControlLargeRewordedAccuracyContentInterval}{$0.6$ to $2.5$}
\newcommand{\ControlLargeRewordedAccuracyLayout}{0.3}
\newcommand{\ControlLargeRewordedAccuracyLayoutInterval}{$-0.7$ to $1.2$}
\newcommand{\ControlLargeContentPositive}{seven}

\newcommand{\ControlLargeLayoutPositive}{four}
\newcommand{\ControlLargeLayoutCorrect}{1.346}
\newcommand{\ControlLargeLayoutDecoy}{1.405}
\newcommand{\ControlLargeTotal}{0.249}
\newcommand{\ControlLargeTotalInterval}{$-0.017$ to $0.516$}

\newcommand{\ControlLargeFinalLoss}{4.66}
\newcommand{\ControlLargeFinalLossRange}{4.64 to 4.69}

\newcommand{\LargestFirstEndpointDifference}{$5.8\times10^{-5}$}
\newcommand{\LargestFirstMarginDifference}{$1.6\times10^{-6}$}
\newcommand{\LargestFirstLossDifference}{$4.8\times10^{-7}$}
\newcommand{\ControlContentSizeDelta}{$0.315$}
\newcommand{\ControlContentSizeInterval}{$[0.010,0.621]$}
\newcommand{\ControlLayoutSizeDelta}{$-0.553$}
\newcommand{\ControlLayoutSizeInterval}{$[-0.869,-0.236]$}
\newcommand{\NewPairs}{21}
\newcommand{\NewUpdates}{11,844}
\newcommand{\NewScores}{161,280}
\newcommand{\NewTotal}{0.299}
\newcommand{\NewTotalInterval}{$0.114$ to $0.483$}
\newcommand{\NewContent}{0.662}
\newcommand{\NewContentInterval}{$0.494$ to $0.830$}
\newcommand{\NewLayout}{$-0.363$}
\newcommand{\NewLayoutInterval}{$-0.473$ to $-0.254$}
\newcommand{\NewRewordedTotal}{0.131}
\newcommand{\NewRewordedTotalInterval}{$0.075$ to $0.187$}
\newcommand{\NewRewordedContent}{0.211}
\newcommand{\NewRewordedContentInterval}{$0.154$ to $0.268$}
\newcommand{\NewRewordedLayout}{$-0.080$}
\newcommand{\NewRewordedLayoutInterval}{$-0.126$ to $-0.034$}
\newcommand{\NewAccuracyTotal}{2.3}
\newcommand{\NewAccuracyTotalInterval}{$1.6$ to $3.0$}
\newcommand{\NewAccuracyContent}{2.8}
\newcommand{\NewAccuracyContentInterval}{$1.7$ to $3.8$}
\newcommand{\NewAccuracyLayout}{$-0.5$}
\newcommand{\NewAccuracyLayoutInterval}{$-1.4$ to $0.4$}

\newcommand{\NewTotalPositive}{16}
\newcommand{\PooledTotal}{0.296}
\newcommand{\PooledTotalInterval}{$0.146$ to $0.445$}
\newcommand{\PooledPairs}{29}

\newcommand{\PooledContent}{0.675}
\newcommand{\PooledContentInterval}{$0.540$ to $0.809$}
\newcommand{\NewLayoutPositive}{one}
\newcommand{\PooledLayout}{$-0.379$}
\newcommand{\PooledLayoutInterval}{$-0.481$ to $-0.277$}
\newcommand{\NewLayoutDrop}{0.363}
\newcommand{\NewLargestGain}{1.585}
\newcommand{\NewSecondGain}{0.699}
\newcommand{\NewWithoutLargest}{0.235}
\newcommand{\NewWithoutLargestInterval}{$0.101$ to $0.368$}
\newcommand{\NewFinalLoss}{4.61}
\newcommand{\NewFinalLossRange}{4.58 to 4.63}
\newcommand{\ReplayPairs}{eight}
\newcommand{\ReplaySteps}{67}
\newcommand{\ReplayEarlyUpdate}{96}

\newcommand{\ReplayForkMargin}{13.11}
\newcommand{\ReplayTotalPeak}{1.751}
\newcommand{\ReplayTotalPeakUpdate}{32}
\newcommand{\ReplayTotalEarly}{0.518}
\newcommand{\ReplayTotalEnd}{0.524}

\newcommand{\ReplayContentEarly}{0.059}

\newcommand{\ReplayContentChange}{0.333}
\newcommand{\ReplayContentChangeInterval}{$0.139$ to $0.528$}
\newcommand{\ReplayContentChangePositive}{eight}
\newcommand{\ReplayLayoutPeak}{1.306}

\newcommand{\ReplayLayoutFall}{0.327}
\newcommand{\ReplayLayoutFallInterval}{$0.138$ to $0.516$}
\newcommand{\ReplayFloorLow}{256}
\newcommand{\ReplayFloorHigh}{288}
\newcommand{\ReplayFloorRateLow}{17.6}
\newcommand{\ReplayFloorRateHigh}{21.6}
\newcommand{\ReplayLateUpdates}{116}
\newcommand{\ReplayLateReadings}{7}
\newcommand{\ReplayLateNet}{0.012}
\newcommand{\ReplayLateRange}{0.015}

\newcommand{\ReplayRankShortEnd}{2.433}
\newcommand{\ReplayColumnRankShortEnd}{2.459}
\newcommand{\ReplayRankLongEnd}{2.197}
\newcommand{\ReplayColumnRankLongEnd}{2.222}
\newcommand{\ReplayRankControlEnd}{2.394}
\newcommand{\ReplayColumnRankControlEnd}{2.427}
\newcommand{\ReplayNearContent}{0.083}
\newcommand{\ReplayNearContentInterval}{$0.010$ to $0.156$}

\newcommand{\ReplayFarContent}{$-0.238$}
\newcommand{\ReplayFarContentInterval}{$-0.316$ to $-0.160$}
\newcommand{\ReplayFarLayout}{1.240}

\newcommand{\ReplayFarTotal}{1.002}

\newcommand{\ReplayFarShortMargin}{0.26}

\newcommand{\ReplaySweepShare}{21}
\newcommand{\ReplayNormShort}{0.417}

\newcommand{\ReplayClippedShort}{0.00}

\newcommand{\ReplayBlockRestShort}{4.861--4.868}
\newcommand{\ReplayHeldNarrowShort}{4.715}
\newcommand{\ReplayHeldWideShort}{5.197}
\newcommand{\ReplayNormLong}{0.436}

\newcommand{\ReplayClippedLong}{0.04}

\newcommand{\ReplayBlockRestLong}{4.792--4.810}
\newcommand{\ReplayHeldNarrowLong}{4.731}
\newcommand{\ReplayHeldWideLong}{4.656}
\newcommand{\ReplayNormControl}{0.426}

\newcommand{\ReplayClippedControl}{0.04}

\newcommand{\ReplayBlockRestControl}{4.919--4.948}
\newcommand{\ReplayHeldNarrowControl}{4.745}
\newcommand{\ReplayHeldWideControl}{4.693}
\newcommand{\ReplayClippedMax}{0.04}
\newcommand{\DurableTuples}{16}
\newcommand{\DurableUpdates}{564}
\newcommand{\DurableWarmup}{20}
\newcommand{\DurableRestartRate}{59.6}
\newcommand{\DurableBound}{0.13}
\newcommand{\DurableReadings}{68}
\newcommand{\DurableScores}{307,200}
\newcommand{\DurableFirstUpdates}{27,072}
\newcommand{\DurableCommonUpdates}{54,144}

\newcommand{\DurableFirstGap}{0.476}
\newcommand{\DurableFirstGapInterval}{$0.370$ to $0.582$}

\newcommand{\DurableFirstLow}{3.21}
\newcommand{\DurableFirstHigh}{3.69}
\newcommand{\DurableEndLow}{1.07}
\newcommand{\DurableEndHigh}{1.26}
\newcommand{\DurableNarrowGap}{0.015}
\newcommand{\DurableNarrowGapInterval}{$-0.028$ to $0.058$}
\newcommand{\DurableNarrowFall}{0.461}
\newcommand{\DurableNarrowFallInterval}{$0.351$ to $0.571$}
\newcommand{\DurableNarrowAttenuation}{$-0.104$}
\newcommand{\DurableNarrowAttenuationInterval}{$-0.152$ to $-0.056$}
\newcommand{\DurableNarrowGapPositive}{9}
\newcommand{\DurableNarrowShare}{3}

\newcommand{\DurableNarrowReworded}{0.028}
\newcommand{\DurableNarrowRewordedInterval}{$0.004$ to $0.051$}
\newcommand{\DurableNarrowAccuracy}{0.08}
\newcommand{\DurableNarrowAccuracyInterval}{$-0.71$ to $0.86$}
\newcommand{\DurableWideGap}{0.134}
\newcommand{\DurableWideGapInterval}{$0.071$ to $0.197$}
\newcommand{\DurableWideFall}{0.342}
\newcommand{\DurableWideFallInterval}{$0.240$ to $0.443$}
\newcommand{\DurableWideAttenuation}{0.015}
\newcommand{\DurableWideAttenuationInterval}{$-0.044$ to $0.074$}
\newcommand{\DurableWideGapPositive}{15}
\newcommand{\DurableWideShare}{28}
\newcommand{\DurableWideContent}{0.072}
\newcommand{\DurableWideContentInterval}{$-0.007$ to $0.150$}
\newcommand{\DurableWideLayout}{0.063}
\newcommand{\DurableWideLayoutInterval}{$0.004$ to $0.121$}
\newcommand{\DurableWideReworded}{0.076}
\newcommand{\DurableWideRewordedInterval}{$0.029$ to $0.122$}
\newcommand{\DurableWideAccuracy}{1.03}
\newcommand{\DurableWideAccuracyInterval}{$0.45$ to $1.61$}
\newcommand{\DurableRewordedFirst}{0.156}
\newcommand{\DurableRewordedFirstInterval}{$0.106$ to $0.205$}
\newcommand{\DurableAccuracyFirst}{3.92}

\newcommand{\DurableLayoutDifference}{0.119}
\newcommand{\DurableLayoutDifferenceInterval}{$0.057$ to $0.182$}
\newcommand{\PrefixOrder}{0.052}
\newcommand{\PrefixOrderInterval}{$-0.026$ to $0.130$}
\newcommand{\PrefixPositive}{12}
\newcommand{\PrefixMatched}{0.062}
\newcommand{\PrefixMatchedInterval}{$0.008$ to $0.117$}
\newcommand{\PrefixReworded}{0.000}
\newcommand{\PrefixRewordedInterval}{$-0.031$ to $0.032$}
\newcommand{\LateRate}{9.85}
\newcommand{\LateGain}{0.096}
\newcommand{\LateGainInterval}{$0.016$ to $0.176$}
\newcommand{\LateGainPositive}{11}
\newcommand{\LateContent}{0.209}
\newcommand{\LateContentInterval}{$0.176$ to $0.243$}
\newcommand{\LateContentPositive}{16}
\newcommand{\LateFiller}{$-0.113$}
\newcommand{\LateFillerInterval}{$-0.200$ to $-0.026$}

\newcommand{\LateShortEnd}{3.283}
\newcommand{\LateShortChangeInterval}{$0.061$ to $0.164$}
\newcommand{\LateShortChange}{0.113}
\newcommand{\LateLongEnd}{3.379}
\newcommand{\LateLongChangeInterval}{$0.130$ to $0.288$}
\newcommand{\LateLongChange}{0.209}
\newcommand{\LateControlEnd}{3.170}
\newcommand{\LateControlChangeInterval}{$-0.084$ to $0.084$}
\newcommand{\LateAccuracyGain}{1.54}
\newcommand{\LateAccuracyGainInterval}{$0.77$ to $2.30$}
\newcommand{\LateForkMargin}{3.170}
\newcommand{\LateForkMarginInterval}{$2.990$ to $3.351$}
\newcommand{\LateForkAccuracy}{76.73}
\newcommand{\LateForkAccuracyInterval}{$74.88$ to $78.58$}
\newcommand{\FreshLargePairs}{15}
\newcommand{\FreshLargeGain}{0.329}
\newcommand{\FreshLargeGainInterval}{$0.179$ to $0.478$}
\newcommand{\FreshLargeGainPositive}{13}
\newcommand{\FreshLargeContent}{0.346}
\newcommand{\FreshLargeContentInterval}{$0.164$ to $0.529$}
\newcommand{\FreshLargeContentPositive}{14}
\newcommand{\FreshLargeFiller}{$-0.018$}
\newcommand{\FreshLargeFillerInterval}{$-0.206$ to $0.171$}
\newcommand{\FreshLargeFillerPositive}{8}
\newcommand{\FreshLargeAccuracy}{2.88}
\newcommand{\FreshLargeAccuracyInterval}{$1.57$ to $4.20$}
\newcommand{\FreshLargeLossChange}{$-1.991$}
\newcommand{\FreshLargeLossChangeInterval}{$-2.374$ to $-1.608$}
\newcommand{\FreshLargeCorrect}{1.991}
\newcommand{\FreshLargeDecoy}{1.663}
\newcommand{\FreshLargeShared}{84}
\newcommand{\FreshLargeReworded}{0.184}
\newcommand{\FreshLargeRewordedInterval}{$0.080$ to $0.287$}
\newcommand{\FreshLargeRewordedAccuracy}{1.26}
\newcommand{\FreshLargeRewordedAccuracyInterval}{$0.16$ to $2.35$}
\newcommand{\FreshLargeRewordedLossChange}{$-1.367$}
\newcommand{\FreshLargeRewordedLossChangeInterval}{$-1.643$ to $-1.090$}
\newcommand{\FillerPairs}{80}
\newcommand{\FillerOrder}{0.101}
\newcommand{\FillerOrderInterval}{$0.074$ to $0.129$}
\newcommand{\FillerOrderPositive}{61}
\newcommand{\FillerShuffled}{0.315}
\newcommand{\FillerShuffledInterval}{$0.275$ to $0.354$}

\newcommand{\FillerIntact}{0.416}
\newcommand{\FillerIntactInterval}{$0.380$ to $0.452$}

\newcommand{\FillerOrderMatched}{0.085}
\newcommand{\FillerOrderMatchedInterval}{$0.065$ to $0.105$}

\newcommand{\FillerShuffledMatched}{$-0.155$}
\newcommand{\FillerShuffledMatchedInterval}{$-0.182$ to $-0.127$}

\newcommand{\FillerIntactMatched}{$-0.070$}
\newcommand{\FillerIntactMatchedInterval}{$-0.095$ to $-0.044$}

\newcommand{\FillerReworded}{0.032}
\newcommand{\FillerRewordedInterval}{$0.019$ to $0.045$}
\newcommand{\NeutralFirstGap}{0.542}
\newcommand{\NeutralFirstGapInterval}{$0.481$ to $0.603$}
\newcommand{\NeutralFinalGap}{0.070}
\newcommand{\NeutralFinalGapInterval}{$0.039$ to $0.102$}
\newcommand{\NeutralExcess}{$-0.065$}
\newcommand{\NeutralExcessInterval}{$-0.099$ to $-0.032$}
\newcommand{\NeutralContent}{0.058}
\newcommand{\NeutralContentInterval}{$0.027$ to $0.090$}
\newcommand{\NeutralFiller}{0.012}
\newcommand{\NeutralFillerInterval}{$-0.020$ to $0.045$}
\newcommand{\NeutralTuples}{32}
\newcommand{\NeutralLength}{128}
\newcommand{\NeutralBound}{0.13}
\newcommand{\NeutralFinalPositive}{24}
\newcommand{\NeutralShare}{13}

\newcommand{\PostSmallTotalRank}{0.24}
\newcommand{\PostSmallTotalRankInterval}{$0.15$ to $0.33$}

\newcommand{\PostMidTotalRank}{0.20}
\newcommand{\PostMidTotalRankInterval}{$0.06$ to $0.33$}

\newcommand{\PostNewTotalRank}{0.15}
\newcommand{\PostNewTotalRankInterval}{$0.11$ to $0.20$}

\newcommand{\PostNewLayoutRank}{$-0.03$}
\newcommand{\PostNewLayoutRankInterval}{$-0.09$ to $0.03$}

\newcommand{\PostNewLayoutSwitchLost}{5.86}
\newcommand{\PostNewLayoutSwitchLostInterval}{$5.44$ to $6.28$}
\newcommand{\PostNewLayoutSwitchGained}{5.37}
\newcommand{\PostNewLayoutSwitchGainedInterval}{$4.78$ to $5.96$}
\newcommand{\PostNewLayoutSwitchNet}{$-0.49$}
\newcommand{\PostNewLayoutSwitchNetInterval}{$-1.36$ to $0.37$}

\newcommand{\PostLargeTotalRank}{0.10}
\newcommand{\PostLargeTotalRankInterval}{$0.03$ to $0.16$}

\newcommand{\PostLargeTotalExcessFirst}{$-0.18$}
\newcommand{\PostLargeTotalExcessFirstInterval}{$-0.61$ to $0.24$}

\newcommand{\PostLargeTotalExcessEnd}{0.59}
\newcommand{\PostLargeTotalExcessEndInterval}{$0.18$ to $1.00$}

\newcommand{\PostLargeTotalExcessPeak}{1.17}

\newcommand{\PostLargeContentAccuracy}{0.8}
\newcommand{\PostLargeContentAccuracyInterval}{$-1.5$ to $3.1$}

\newcommand{\PostLargeContentRank}{0.06}
\newcommand{\PostLargeContentRankInterval}{$-0.10$ to $0.21$}

\newcommand{\PostLargeContentRewordedAccuracy}{1.6}
\newcommand{\PostLargeContentRewordedAccuracyInterval}{$0.6$ to $2.5$}

\newcommand{\PostSharedShareLow}{62}
\newcommand{\PostSharedShareHigh}{83}

\newcommand{\PostFirstWindow}{34 to 38}
\newcommand{\PostEarlyWindow}{69 to 73}

\newcommand{\PostReadingSteps}{38}
\newcommand{\PostEightCandidateShare}{84}
\newcommand{\PostFewestCandidates}{six}
\newcommand{\PostMeasuresTable}{\begin{tabular}{lrrrr} \toprule  & & Same-document history & Filler history & Total \\ Measure & Context 64 & (256 minus control) & (control minus 64) & (256 minus 64) \\ \midrule \multicolumn{5}{l}{\emph{12M}} \\ Preference margin (bits) & 3.34 & $ +0.392\; [0.309, 0.474] $ & $ +0.133\; [0.003, 0.262] $ & $ +0.524\; [0.414, 0.635] $ \\ Two-choice accuracy (points) & 79.02 & $ +3.00\; [2.24, 3.77] $ & $ +0.42\; [-1.41, 2.24] $ & $ +3.42\; [2.16, 4.68] $ \\ Rank improvement (positions) & 2.43 & $ +0.197\; [0.144, 0.250] $ & $ +0.039\; [-0.091, 0.169] $ & $ +0.236\; [0.147, 0.325] $ \\ Normalized loss reduction (bits) & 2.77 & $ +0.228\; [0.103, 0.354] $ & $ +0.128\; [-0.074, 0.329] $ & $ +0.356\; [0.164, 0.548] $ \\ \midrule \multicolumn{5}{l}{\emph{353M, first eight pairs}} \\ Preference margin (bits) & 4.41 & $ +0.707\; [0.431, 0.983] $ & $ -0.420\; [-0.709, -0.131] $ & $ +0.287\; [-0.037, 0.612] $ \\ Two-choice accuracy (points) & 85.20 & $ +2.33\; [0.44, 4.22] $ & $ +0.42\; [-1.69, 2.53] $ & $ +2.75\; [0.79, 4.71] $ \\ Rank improvement (positions) & 2.00 & $ +0.162\; [0.029, 0.296] $ & $ +0.034\; [-0.108, 0.176] $ & $ +0.197\; [0.061, 0.333] $ \\ Normalized loss reduction (bits) & 2.01 & $ +0.248\; [0.072, 0.425] $ & $ +0.073\; [-0.132, 0.278] $ & $ +0.321\; [0.162, 0.481] $ \\ \midrule \multicolumn{5}{l}{\emph{353M, 21 new pairs}} \\ Preference margin (bits) & 4.38 & $ +0.662\; [0.494, 0.830] $ & $ -0.363\; [-0.473, -0.254] $ & $ +0.299\; [0.114, 0.483] $ \\ Two-choice accuracy (points) & 85.71 & $ +2.77\; [1.72, 3.83] $ & $ -0.49\; [-1.36, 0.37] $ & $ +2.28\; [1.55, 3.01] $ \\ Rank improvement (positions) & 1.97 & $ +0.186\; [0.115, 0.257] $ & $ -0.032\; [-0.091, 0.028] $ & $ +0.154\; [0.109, 0.200] $ \\ Normalized loss reduction (bits) & 1.94 & $ +0.257\; [0.133, 0.380] $ & $ -0.034\; [-0.121, 0.052] $ & $ +0.222\; [0.078, 0.367] $ \\ \midrule \multicolumn{5}{l}{\emph{1B}} \\ Preference margin (bits) & 4.13 & $ +0.309\; [0.051, 0.567] $ & $ -0.059\; [-0.308, 0.189] $ & $ +0.249\; [-0.017, 0.516] $ \\ Two-choice accuracy (points) & 80.90 & $ +0.82\; [-1.46, 3.10] $ & $ +0.49\; [-2.45, 3.43] $ & $ +1.31\; [0.15, 2.47] $ \\ Rank improvement (positions) & 2.30 & $ +0.056\; [-0.100, 0.212] $ & $ +0.041\; [-0.148, 0.229] $ & $ +0.097\; [0.029, 0.165] $ \\ Normalized loss reduction (bits) & 2.65 & $ +0.076\; [-0.158, 0.311] $ & $ +0.192\; [-0.130, 0.515] $ & $ +0.269\; [0.032, 0.506] $ \\ \bottomrule \end{tabular}}
\newcommand{\PostTimeCourseTable}{\begin{tabular}{lrrrrrrrr} \toprule  & \multicolumn{8}{c}{Updates after the fork} \\ \cmidrule(lr){2-9} Correct-answer loss reduction & 34--38 & 69--73 & 140--144 & 210--214 & 281--285 & 351--355 & 421--425 & 562--564 \\ \midrule \multicolumn{9}{l}{\emph{12M}} \\ Learned people & $+2.77$ & $+2.40$ & $+2.00$ & $+2.14$ & $+1.97$ & $+1.72$ & $+1.78$ & $+1.87$ \\ Low-exposure people & $+2.15$ & $+1.63$ & $+1.40$ & $+1.44$ & $+1.29$ & $+1.03$ & $+1.12$ & $+1.16$ \\ Excess & $+0.61$ & $+0.77$ & $+0.60$ & $+0.70$ & $+0.69$ & $+0.69$ & $+0.66$ & $+0.70$ \\ \midrule \multicolumn{9}{l}{\emph{353M, first eight pairs}} \\ Learned people & $+2.29$ & $+2.75$ & $+2.69$ & $+2.55$ & $+2.13$ & $+1.75$ & $+1.87$ & $+1.80$ \\ Low-exposure people & $+2.39$ & $+2.07$ & $+2.07$ & $+1.95$ & $+1.69$ & $+1.42$ & $+1.52$ & $+1.49$ \\ Excess & $-0.10$ & $+0.68$ & $+0.62$ & $+0.60$ & $+0.44$ & $+0.32$ & $+0.35$ & $+0.31$ \\ \midrule \multicolumn{9}{l}{\emph{353M, 21 new pairs}} \\ Learned people & $+2.41$ & $+2.50$ & $+2.34$ & $+1.97$ & $+1.97$ & $+1.71$ & $+1.72$ & $+1.67$ \\ Low-exposure people & $+2.50$ & $+1.88$ & $+1.64$ & $+1.45$ & $+1.43$ & $+1.32$ & $+1.34$ & $+1.30$ \\ Excess & $-0.08$ & $+0.62$ & $+0.70$ & $+0.51$ & $+0.54$ & $+0.39$ & $+0.38$ & $+0.37$ \\ \midrule \multicolumn{9}{l}{\emph{1B}} \\ Learned people & $+2.81$ & $+3.76$ & $+2.91$ & $+2.70$ & $+1.98$ & $+1.86$ & $+1.90$ & $+1.89$ \\ Low-exposure people & $+2.99$ & $+2.64$ & $+1.89$ & $+1.66$ & $+1.19$ & $+1.15$ & $+1.27$ & $+1.30$ \\ Excess & $-0.18$ & $+1.12$ & $+1.01$ & $+1.04$ & $+0.79$ & $+0.70$ & $+0.63$ & $+0.59$ \\ \bottomrule \end{tabular}}
\newcommand{\PostEndpointTable}{\begin{tabular}{lrrr} \toprule Contrast & Learned people & Low-exposure people & Excess \\ \midrule \multicolumn{4}{l}{\emph{12M}} \\ 256 minus control & $ +0.79\; [0.62, 0.97] $ & $ +0.42\; [0.20, 0.64] $ & $ +0.37\; [0.09, 0.66] $ \\ Control minus 64 & $ +1.07\; [0.84, 1.31] $ & $ +0.74\; [0.59, 0.90] $ & $ +0.33\; [0.09, 0.57] $ \\ 256 minus 64 & $ +1.87\; [1.64, 2.09] $ & $ +1.16\; [0.93, 1.40] $ & $ +0.70\; [0.43, 0.97] $ \\ \midrule \multicolumn{4}{l}{\emph{353M, first eight pairs}} \\ 256 minus control & $ +1.12\; [0.71, 1.54] $ & $ +0.77\; [0.33, 1.20] $ & $ +0.36\; [0.12, 0.60] $ \\ Control minus 64 & $ +0.67\; [0.20, 1.15] $ & $ +0.73\; [0.39, 1.06] $ & $ -0.05\; [-0.53, 0.42] $ \\ 256 minus 64 & $ +1.80\; [1.31, 2.29] $ & $ +1.49\; [1.17, 1.82] $ & $ +0.31\; [0.02, 0.59] $ \\ \midrule \multicolumn{4}{l}{\emph{353M, 21 new pairs}} \\ 256 minus control & $ +1.02\; [0.78, 1.25] $ & $ +0.64\; [0.38, 0.89] $ & $ +0.38\; [0.22, 0.54] $ \\ Control minus 64 & $ +0.65\; [0.47, 0.83] $ & $ +0.66\; [0.44, 0.89] $ & $ -0.01\; [-0.14, 0.12] $ \\ 256 minus 64 & $ +1.67\; [1.39, 1.95] $ & $ +1.30\; [1.09, 1.51] $ & $ +0.37\; [0.22, 0.51] $ \\ \midrule \multicolumn{4}{l}{\emph{1B}} \\ 256 minus control & $ +0.55\; [-0.07, 1.16] $ & $ +0.33\; [-0.01, 0.66] $ & $ +0.22\; [-0.18, 0.62] $ \\ Control minus 64 & $ +1.35\; [0.96, 1.73] $ & $ +0.97\; [0.61, 1.33] $ & $ +0.37\; [0.14, 0.61] $ \\ 256 minus 64 & $ +1.89\; [1.43, 2.35] $ & $ +1.30\; [0.93, 1.67] $ & $ +0.59\; [0.18, 1.00] $ \\ \bottomrule \end{tabular}}
\newcommand{\PostRelationsTable}{\begin{tabular}{lrrr} \toprule  & Same-document history & Filler history & Total \\ Relation & (256 minus control) & (control minus 64) & (256 minus 64) \\ \midrule \multicolumn{4}{l}{\emph{12M}} \\ Birthplace & $ +0.430\; [0.098, 0.762] $ & $ +0.224\; [-0.092, 0.539] $ & $ +0.654\; [0.447, 0.862] $ \\ University & $ +0.497\; [0.256, 0.738] $ & $ +0.137\; [-0.198, 0.472] $ & $ +0.634\; [0.328, 0.941] $ \\ Major & $ +0.599\; [0.411, 0.787] $ & $ -0.025\; [-0.231, 0.181] $ & $ +0.574\; [0.366, 0.781] $ \\ Employer & $ +0.541\; [0.197, 0.885] $ & $ +0.166\; [-0.171, 0.502] $ & $ +0.707\; [0.309, 1.104] $ \\ Birth year & $ -0.109\; [-0.413, 0.196] $ & $ +0.162\; [-0.126, 0.450] $ & $ +0.053\; [-0.187, 0.293] $ \\ Birth year minus the other four & $ -0.626\; [-0.991, -0.260] $ & $ +0.037\; [-0.248, 0.321] $ & $ -0.589\; [-0.820, -0.358] $ \\ \midrule \multicolumn{4}{l}{\emph{353M, first eight pairs}} \\ Birthplace & $ +0.670\; [0.312, 1.028] $ & $ -0.359\; [-0.806, 0.089] $ & $ +0.312\; [-0.135, 0.758] $ \\ University & $ +0.609\; [-0.031, 1.248] $ & $ -0.526\; [-1.545, 0.494] $ & $ +0.083\; [-0.672, 0.838] $ \\ Major & $ +0.733\; [0.265, 1.200] $ & $ -0.486\; [-1.020, 0.048] $ & $ +0.246\; [-0.331, 0.824] $ \\ Employer & $ +0.875\; [0.257, 1.492] $ & $ -0.253\; [-0.698, 0.192] $ & $ +0.621\; [0.042, 1.200] $ \\ Birth year & $ +0.649\; [0.111, 1.187] $ & $ -0.475\; [-1.084, 0.134] $ & $ +0.174\; [-0.281, 0.628] $ \\ Birth year minus the other four & $ -0.073\; [-0.591, 0.445] $ & $ -0.069\; [-0.793, 0.656] $ & $ -0.142\; [-0.696, 0.412] $ \\ \midrule \multicolumn{4}{l}{\emph{353M, 21 new pairs}} \\ Birthplace & $ +0.728\; [0.456, 1.000] $ & $ -0.460\; [-0.722, -0.198] $ & $ +0.268\; [-0.032, 0.568] $ \\ University & $ +0.726\; [0.442, 1.010] $ & $ -0.384\; [-0.622, -0.145] $ & $ +0.342\; [0.017, 0.668] $ \\ Major & $ +0.858\; [0.515, 1.200] $ & $ -0.567\; [-0.914, -0.220] $ & $ +0.291\; [0.061, 0.520] $ \\ Employer & $ +0.514\; [0.183, 0.844] $ & $ -0.397\; [-0.669, -0.124] $ & $ +0.117\; [-0.254, 0.488] $ \\ Birth year & $ +0.486\; [0.295, 0.676] $ & $ -0.009\; [-0.276, 0.258] $ & $ +0.477\; [0.232, 0.722] $ \\ Birth year minus the other four & $ -0.221\; [-0.476, 0.034] $ & $ +0.443\; [0.169, 0.717] $ & $ +0.222\; [-0.064, 0.508] $ \\ \midrule \multicolumn{4}{l}{\emph{1B}} \\ Birthplace & $ +0.305\; [-0.193, 0.803] $ & $ -0.007\; [-0.626, 0.611] $ & $ +0.298\; [-0.385, 0.981] $ \\ University & $ +0.489\; [-0.017, 0.995] $ & $ -0.121\; [-0.427, 0.184] $ & $ +0.368\; [-0.048, 0.783] $ \\ Major & $ +0.333\; [-0.247, 0.914] $ & $ +0.042\; [-0.806, 0.890] $ & $ +0.375\; [-0.280, 1.030] $ \\ Employer & $ +0.357\; [-0.115, 0.829] $ & $ +0.080\; [-0.253, 0.413] $ & $ +0.437\; [0.148, 0.726] $ \\ Birth year & $ +0.060\; [-0.316, 0.436] $ & $ -0.290\; [-0.852, 0.272] $ & $ -0.231\; [-0.739, 0.277] $ \\ Birth year minus the other four & $ -0.311\; [-0.838, 0.215] $ & $ -0.289\; [-0.767, 0.189] $ & $ -0.600\; [-1.046, -0.154] $ \\ \bottomrule \end{tabular}}
\newcommand{\PostAdjustedMarginTable}{\begin{tabular}{lrrr}\toprule Panel ($n$) & Long $-$ short & Long $-$ control & Control $-$ short \\ \midrule 12M (8) & $ 0.524\;[0.329, 0.720] $ & $ 0.392\;[0.246, 0.537] $ & $ 0.133\;[-0.096, 0.361] $ \\ 353M (8) & $ 0.287\;[-0.286, 0.860] $ & $ 0.707\;[0.220, 1.194] $ & $ -0.420\;[-0.930, 0.091] $ \\ 353M, new pairs (21) & $ 0.299\;[0.013, 0.585] $ & $ 0.662\;[0.401, 0.923] $ & $ -0.363\;[-0.533, -0.194] $ \\ 1B (8) & $ 0.249\;[-0.221, 0.720] $ & $ 0.309\;[-0.147, 0.764] $ & $ -0.059\;[-0.498, 0.379] $ \\ \bottomrule\end{tabular}}

\begin{document}
\maketitle

\begin{abstract}

We test whether longer training context helps a language model (LM) remember which facts belong to which people. Using fictional biographies taught to 12M-, 353M- and 1B-parameter decoders under a short 1,024-update (4.2M-token) early-training budget, we save a checkpoint at update 460 and continue two copies on identical targets in 64- or 256-token sequences for the remaining 564 updates. On a teacher-forced probe of facts shown 64 or 128 times, both arms lose most of their fork preference (\LostLow--\LostHigh\%). In our first eight pairs per size, longer context lowers correct-answer loss by 1.8 to 1.9 bits, but most of that advantage also applies to another person's answer; person-specific preference gains are clear at 12M and unresolved at 353M and 1B. Independent replications confirm modest final gains of \NewTotal{} bits (+\NewAccuracyTotal{} percentage points in two-choice accuracy) in \NewPairs{} new 353M pairs and \FreshLargeGain{} bits (95\% interval \FreshLargeGainInterval{}, +\FreshLargeAccuracy{} points) in \FreshLargePairs{} new 1B pairs. On the unprefixed probe, same-document history beats unrelated filler in every panel with that control, while filler alone helps at 12M, hurts at 353M and is unresolved at 1B. At 12M, a repeat on \FillerPairs{} three-arm seed sets finds a \FillerOrder{}-bit advantage for intact over shuffled order (\FillerOrderInterval{}), while \FillerShuffled{} bits over filler survive shuffling; switching late at \LateRate\% of peak learning rate still yields \LateGain{} bits (\LateGainInterval{}). Continuing finished 12M training states for \DurableUpdates{} updates on common text under a restarted learning rate attenuates the gap from \DurableFirstGap{} bits to \DurableNarrowGap{} (64-token sequences) and \DurableWideGap{} (256-token sequences, only the latter excluding zero), and in \NeutralTuples{} further 12M seed sets in common \NeutralLength{}-token sequences from \NeutralFirstGap{} to \NeutralFinalGap{} bits (\NeutralFinalGapInterval{}), remaining above zero yet inside the $\pm\NeutralBound$-bit negligible bound.
\end{abstract}

\section{Introduction}
\label{sec:intro}

\citet{chang} measured forgetting by tracking the probability of a correct answer after a language model (LM) encountered a fictional fact during pretraining. While continuing training on longer sequences is a standard way to extend a pretrained model's context window \citep{xiong}, it is less clear how changing context length after acquisition affects previously learned facts. We continue to explore this by testing whether longer context (256 vs 64 tokens) improves recall of fictional biographies across three model sizes (12M, 353M and 1B parameters). To ensure that we only examine the effect of context length on stored facts, the context is changed after acquisition by using the same checkpoint (the \emph{fork}) which is saved once the biographies have been learned. These checkpoints are then used at both 64 and 256 positions respectively while never being shown the biographies again.

To separate person-specific recall from general answer familiarity, which \citet{holtzman} showed can distort multiple-choice rankings, our probe pairs people with equal biography exposure and scores both directions of every swap. In a birthplace swap, each town appears once as the correct answer and once as the decoy, so any shared shift in an answer's prior log probability cancels from the average preference score. Our initial confirmation used eight new pairs per size, followed by targeted controls and independent replications. Throughout, we distinguish analyses whose plans and decision rules were fixed before training (registered or pre-specified) from descriptive and post hoc summaries (Appendix~\ref{app:plans}).

Our main findings are:
\begin{itemize}
\item \textbf{Raw answer loss overstates person-specific retention.} Across 8 paired runs for each model size, longer context lowered correct-answer loss by 1.8 to 1.9 bits, but most of that drop also applied to another person's answer. Preference gains averaged \ControlTotal{} bits at 12M, \ControlMidTotal{} at 353M and \LargeMargin{} at 1B (with the latter two intervals including zero).
\item \textbf{Reruns confirm a smaller gain at all three sizes.} Additional runs show final gains of \NewTotal{} bits at 353M (\NewPairs{} pairs) and \FreshLargeGain{} bits at 1B (\FreshLargePairs{} pairs).
\item \textbf{Same-document history beats unrelated filler on the unprefixed probe, mostly independent of token order.} Replacing same-document history with unrelated filler lowered preference at every size on the unprefixed probe, while adding filler alone helped at 12M, hurt at 353M and was unresolved at 1B. At 12M, an \FillerPairs{} three-arm seed-set repeat showed that intact token order accounts for \FillerOrder{} bits while most of the same-document advantage survived shuffling (\FillerShuffled{} bits over filler), though both same-document arms trailed filler when a matched 64-token unrelated prefix preceded the test probe; delaying the context switch below a tenth of peak learning rate still gave a small gain.
\item \textbf{Most of the 12M advantage attenuates with further training.} Continuing \DurableTuples{} 12M seed sets (with optimizer state) for \DurableUpdates{} updates under a restarted learning rate reduced the \DurableFirstGap{}-bit gap to \DurableNarrowGap{} bits in 64-token sequences and \DurableWideGap{} in 256-token sequences (only the latter excluding zero), and in \NeutralTuples{} seed sets continued in a common \NeutralLength{}-token layout a \NeutralFirstGap{}-bit gap fell to \NeutralFinalGap{} bits (\NeutralFinalGapInterval{}), remaining above zero yet inside the $\pm\NeutralBound$-bit negligible bound.
\end{itemize}

\section{Related work}

\paragraph{Tracking facts across training stages.}
Synthetic biographies make it possible to control which facts a model has encountered and how it can be asked about them \citep{allen-zhu}. \citet{chang} injected facts during pretraining and tracked how acquisition and forgetting depend on factors including duplication and batch size. \citet{chen} examined how learning factoids in successive stages affects recall of earlier factoids, including how the content of later training influences interference. In their setting the later training data differ between conditions. Our copies, by contrast, start from the same fork and see the same subsequent tokens and targets in order, which isolates the effect of changing which within-document histories are available after acquisition.

\paragraph{Forgetting and probing factual knowledge.}
Sequential training can overwrite earlier associations, a problem first described as catastrophic interference \citep{mccloskey} and later addressed by protecting parameters important to earlier tasks \citep{kirkpatrick}. Continual fine-tuning of LLMs also erodes general knowledge \citep{luo}, and continual pretraining must balance retaining old facts against acquiring new ones \citep{jang}. Cloze-style probes established that pretrained models store relational facts that can be queried directly \citep{petroni}, although recall falls for facts that appear rarely in pretraining \citep{kandpal}. Studies of fact acquisition on synthetic biographies trace how recall emerges during training and how the data distribution shapes it \citep{zucchet}. These studies vary what the model trains on after acquisition. We instead hold the subsequent data fixed and vary only the attention layout. A related line measures the forgetting of individual training examples. \citet{toneva} count examples that pass from correctly to incorrectly classified during training, \citet{tirumala} report that LLMs memorize faster and tend to forget less, and \citet{jagielski} show that examples seen early in training are forgotten as training continues. These measures follow the example itself. Our probe adds a matched decoy, which separates a retained fact from an answer string that has only stayed likely.

\paragraph{Training context and boundaries.}
\citet{ding} show that splitting documents into fixed-length training sequences truncates their context, and that packing which avoids truncation improves downstream performance and reduces closed-domain hallucination. Our 64-position continuation resembles such truncation, applied within documents after the facts have been acquired. \citet{zhao} show that masking across document boundaries and composing sequences from related text change pretraining outcomes. Our intervention opens artificial boundaries \emph{within} source spans, with the original document boundaries intact. Both arms predict the targets at the artificial boundaries. Long-context adaptation studies such as \citet{xiong} and \citet{longred} examine longer contexts in pretrained models, including the short-text degradation that can accompany extension. \citet{uzunoglu} hypothesize that informative training context can reduce pressure to internalize knowledge and report an intermediate optimum for closed-book multiple-choice performance when context length varies throughout pretraining. Their hypothesis concerns acquisition and gives no clear prediction for facts already stored in the weights. Reduced pressure to internalize could weaken their retention, but it could equally mean that later text changes the weights less and overwrites less. Our primary outcome favors the longer context at 12M and in the independent replication panels at 353M and 1B. We do not read this as evidence for or against their hypothesis. The settings also differ: they vary context throughout pretraining and measure downstream question answering, whereas we change context after acquisition and measure the planted facts directly. This lets us test durability of a common learned state under a single change in context. Work on in-context and in-weights learning asks when a model answers from its context and when from its weights. \citet{chan} tie the balance to properties of the training distribution, and \citet{singh} find that in-context learning can fade with further training and give way to in-weights learning. Our probe supplies no supporting context, so it measures in-weights recall only, while the two arms differ in how much context is available during training.

\paragraph{Answer familiarity and wording.}
\citet{holtzman} motivate controlling for a completion's prior likelihood when comparing candidate strings. Our reciprocal comparison instead obtains exact balance from the counterfactual pairs: within each relation and exposure group, every answer is scored equally often in the correct and decoy roles. ParaRel documents sensitivity to paraphrase in factual probes \citep{elazar}. We therefore designate the original wording as primary and measure transfer with two fixed alternative wordings, holding the candidate strings fixed. Two existing measures also score a target against alternatives. The exposure measure of \citet{carlini} ranks an inserted sequence among candidate sequences, and \citet{meng} evaluate an edited fact for specificity, that is, whether facts about other subjects stay unchanged. We compare each answer with one matched answer from another person. \citet{berglund} show that a model trained on a statement in one direction can fail to answer in the reverse direction. All our prompts ask in the trained direction, from name to attribute, so the held-out wordings test a change of form and not of direction.

\section{Paired experiment}

\paragraph{Facts and models.}
For each pair, we teach a randomly initialized decoder biographies for 64 fictitious people. Each biography has five facts: birthplace, university, field of study, employer and birth year. Eight people receive each of eight exposure counts (1, 2, 4, 8, 16, 32, 64 and 128), for 2,040 biography presentations. The probe uses the 80 facts from the 16 people in the two highest exposure groups, fixed before training. We adapt the generator, decoder and optimizer from \citet{benchmark}. All three decoders use 32-dimensional rotary attention heads \citep{rope}, RMS normalization \citep{rmsnorm}, SwiGLU feed-forward layers \citep{swiglu} and a 1,024-token byte-level BPE vocabulary \citep{bpe}. Muon \citep{muon} updates the hidden weight matrices and Adam \citep{adam} the remaining parameters (Appendix~\ref{app:methods}). Their configurations appear in Table~\ref{tab:architectures} in Appendix~\ref{app:methods}.

\paragraph{Intervention.}
A shared acquisition run takes 460 updates at context 64, with biography injection during the final 256 updates. At the fork, we save and separately restore the model, optimizer and random-generator states for each continuation. The confirmation fork falls at update 460 of 1,024, when the cosine schedule is still at about 60\% of its peak rate (0.0024), so both continuations train at substantial learning rates. Both arms train for 564 additional updates on FineWeb-Edu \citep{fineweb}. Each continuation batch draws 16 in-document spans of 257 tokens. We shift each span to obtain 256 next-token targets before reshaping. The \emph{short arm} processes 64 sequences of 64 tokens, with attention confined to the row. The \emph{long arm} processes 16 sequences of 256 tokens and can attend across the three internal boundaries in each span. Both predict exactly the same 4,096 targets per update and follow the same learning-rate schedule. Each path sees 4,194,304 target tokens (Figure~\ref{fig:fork} in Appendix~\ref{app:methods}). This budget is small: \TargetsPerParameterSmall{} target tokens per parameter at 12M and \TargetsPerParameterLarge{} at 1B. The registered runs logged training loss only for the history-matched control introduced below. Over its final 64 updates that training loss was \ControlFinalLoss{}, \ControlMidFinalLoss{} and \ControlLargeFinalLoss{} bits per target at 12M, 353M and 1B, so the larger models are not much ahead in training loss here and the size axis is largely nominal. Loss on held-out natural text for all three layouts exists only at 12M (Appendix~\ref{app:replay}). With a 1,024-token vocabulary, 64 positions hold roughly a sentence and 256 roughly a paragraph. Appendix~\ref{app:methods} lists the checks the training runs made.

\paragraph{Person--answer preference.}
For each relation and exposure group, we score the eight answers under each of the eight names. The prompt supplies a name and relation, and the model is given the candidate answer token by token. Define the answer loss in bits as
\[
  L(a\mid q)=-\sum_t\log_2 p(a_t\mid q,a_{<t}).
\]
For person $i$ and decoy $j$, the preference margin is
$M_{ij}=L(a_j\mid q_i)-L(a_i\mid q_i)$.
A positive margin favors the correct answer. Within each group we enumerate all perfect matchings of the eight people into four pairs, requiring a different tokenized answer on each edge. We weight the valid matchings equally and score both directions of each swap. A repeated value can occur in a group and its holders can be matched to people with different answers. Every person contributes once in each role per matching. We give each person, relation and exposure group equal weight. Choice accuracy counts a positive margin as one and a tie as one half.

\paragraph{Registered outcomes.}
The primary outcome is the difference in mean original-wording preference at the end of the context-256 and context-64 continuations. Because both final checkpoints start from the same fork, this difference equals the difference between the two arms' changes from the fork. The transfer outcome averages the two held-out wordings within each seed before computing the paired difference. We calculate two-sided Student $t$ intervals over the eight paired gains within each architecture, with seven degrees of freedom. Each 95\% interval is marginal for its size and outcome. The registered practical band is $\pm0.1$ bit. The protocol did not define a replication rule. We therefore call a gain \emph{clear} when its interval clears the practical band and \emph{unresolved} when the interval includes zero. This labeling is our post hoc reading of the registered intervals. A wording passes the acquisition check when the lower interval limits at the fork exceed zero for preference and 50\% for choice accuracy.

\begin{figure}[htbp]
\centering
\begin{tikzpicture}[x=13mm, y=5.6mm, font=\footnotesize,
  own/.style={draw, fill=black!14, minimum width=13mm, minimum height=4.6mm, inner sep=0pt, anchor=south west},
  other/.style={draw, densely dashed, fill=white, minimum width=13mm, minimum height=4.6mm, inner sep=0pt, anchor=south west}]
\node[anchor=east] at (-0.25, 0.42) {Context 256};
\foreach \k in {0,...,3} \node[own] at (\k, 0) {$B_{\k}$};
\node[anchor=east] at (-0.25, -2.48) {Control};
\foreach \k in {0,...,3} \node[own] at (\k, -1.4-\k) {$B_{\k}$};
\foreach \k/\n in {1/0, 2/0, 2/1, 3/0, 3/1, 3/2} \node[other] at (\n, -1.4-\k) {U};
\node[anchor=east] at (-0.25, -5.38) {Context 64};
\foreach \k in {0,...,3} \node[own] at (1.25*\k, -5.8) {$B_{\k}$};
\end{tikzpicture}
\caption{Layouts for one 256-target span. $B_0$ to $B_3$ are its four 64-target blocks, and each line is one attention row. U marks 64 unscored tokens from a different document. In the control every target has as many visible positions as under context 256. Under context 64 each block is a separate row.}
\label{fig:control}
\end{figure}
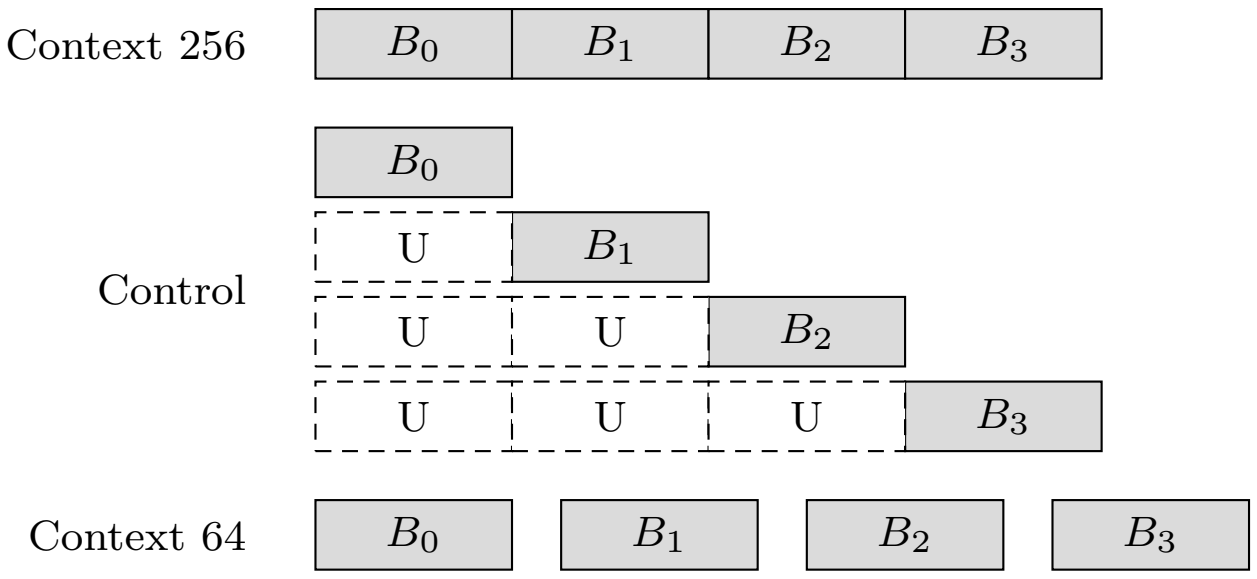

\paragraph{History-matched control.}
The intervention changes two things at once. The long arm gives each target earlier text from its own document, and it also gives most targets a longer history, because no target in the short arm has more than 64 visible positions. After the confirmation, we added a third continuation to separate the two (Figure~\ref{fig:control}). We ran it first for the eight 12M pairs, as a registered stage, and then, as pre-specified second and third stages, for the eight 353M pairs and the eight 1B pairs. The control splits each 256-target span into its four 64-target blocks. It places block $k$ ($k=0,\dots,3$) in a row of its own, after $64k$ tokens of contiguous text from a different document. Every target therefore has exactly as many visible positions as in the long arm, but nothing before its own block comes from its own document. The added tokens are inputs only. The loss averages over the same 4,096 targets per update as in the other two arms, with the same schedule, optimizers and clipping.

The control defines two contrasts, which sum exactly to the original gain. The \emph{same-document-history} contrast, long arm minus control, compares same-document history with other-document filler at a fixed history length. The \emph{filler-history} contrast, control minus short arm, compares filler history with none. The plans call them the content and history-length contrasts; Section~\ref{sec:scope} explains why we do not treat them as clean estimates of either. The control's primary outcome is the same-document-history contrast on the original-wording margin, and the rules for reading both contrasts were written down before each stage was trained. Under our pre-specified rules, same-document content contributes if the interval for the first contrast stays above zero, history length contributes if the interval for the second stays above zero and explains the gain if the first interval also falls within the practical band, unrelated context interferes if the second interval stays below zero, and otherwise the result is unresolved. Each control run first replays acquisition and continues only if the replayed fork reproduces the recorded fork losses, and at 353M and 1B it computes the control loss in four passes (Appendix~\ref{app:control}).

\paragraph{New 353M pairs.}
After seeing the 353M results, we trained \NewPairs{} further pairs at that size on model, fact and stream seeds that no earlier run had used. Each pair received the acquisition and all three continuations under the unchanged training setup, probes and checks. We chose \NewPairs{} pairs to give 80\% power for a 0.25-bit gain, using the between-pair standard deviation of the first eight (Section~\ref{sec:scope}). The primary outcome is the context-256 minus context-64 difference in original-wording margin, with a paired interval over the new pairs alone. The gain is confirmed if that interval stays above zero, negligible if it falls within $\pm0.1$ bit and unresolved otherwise. The two findings of the 353M control reported in Section~\ref{sec:results}, a positive same-document-history contrast and a negative filler-history contrast, are replication outcomes on the same margin. Under our pre-specified rules, same-document content replicates if the interval for context 256 minus control stays above zero, and interference from unrelated context replicates if the interval for control minus context 64 stays below zero. The first eight pairs take no part in these tests, because we decided to train more pairs after seeing them. These rules were committed to the version history in a study plan before the run started and repeated in the run's registration file (Appendix~\ref{app:extension}).

\paragraph{Independent 1B replication.}
After the original eight 1B pairs yielded an interval spanning zero, we registered \FreshLargePairs{} new model, biography and stream seed sets. For each seed set we trained all three continuations from its own checkpoint at update 460. The primary test used the new pairs alone. Its registered rule supports a positive gain if the paired 95\% interval for the original-wording long-minus-short margin stays above zero (Appendix~\ref{app:fresh-large}).

\section{Results}
\label{sec:results}

Section~\ref{sec:planned} gives the registered and pre-specified results at the end of training. Sections~\ref{sec:posthoc} and~\ref{sec:replay} add analyses chosen after those were known: a post hoc re-analysis of the archived records and an exploratory replay of the 12M pairs. Section~\ref{sec:durability} reports two pre-specified follow-ups that train the 12M final checkpoints further. Section~\ref{sec:order-late} reports two subsequent registered 12M experiments and a pre-specified repeat of one of them. Table~\ref{tab:overview} lists the experimental panels, their planning status and their primary outcomes.

\begin{table}[htbp]
\centering\footnotesize
\setlength{\tabcolsep}{4pt}
\caption{Overview of the experimental panels. The exploratory 12M replay is in Section~\ref{sec:replay}. Primary outcomes are paired mean differences in original-wording preference margin (bits per answer), with marginal 95\% Student intervals in parentheses. Status follows Section~\ref{sec:intro} and Appendix~\ref{app:plans}.}
\label{tab:overview}
\begin{tabular}{@{}lllcll@{}}
\toprule
Panel & Size & $n$ & Fork & Status & Primary outcome (95\% interval) \\
\midrule
Confirmation & 12M & 8 & 460 & Registered & Long$-$short: $+\ControlTotal$ (\ControlTotalInterval) \\
Confirmation & 353M & 8 & 460 & Registered & Long$-$short: $+\ControlMidTotal$ (\ControlMidTotalInterval) \\
Confirmation & 1B & 8 & 460 & Registered & Long$-$short: $+\LargeMargin$ (\LargeInterval) \\
History control & 12M & 8 & 460 & Registered & Long$-$control: $+\ControlContent$ (\ControlContentInterval) \\
History control & 353M & 8 & 460 & Pre-specified & Long$-$control: $+\ControlMidContent$ (\ControlMidContentInterval) \\
History control & 1B & 8 & 460 & Pre-specified & Long$-$control: $+\ControlLargeContent$ (\ControlLargeContentInterval) \\
353M replication & 353M & \NewPairs & 460 & Registered & Long$-$short: $+\NewTotal$ (\NewTotalInterval) \\
1B replication & 1B & \FreshLargePairs & 460 & Registered & Long$-$short: $+\FreshLargeGain$ (\FreshLargeGainInterval) \\
Durability (64 / 256) & 12M & \DurableTuples & 460 & Pre-specified & Long$-$short: $+\DurableNarrowGap$ (\DurableNarrowGapInterval) / $+\DurableWideGap$ (\DurableWideGapInterval) \\
Prefix order & 12M & 16 & 460 & Registered & Intact$-$shuffled: $+\PrefixOrder$ (\PrefixOrderInterval) \\
Prefix order, repeat & 12M & \FillerPairs & 460 & Pre-specified & Intact$-$shuffled: $+\FillerOrder$ (\FillerOrderInterval) \\
Durability (\NeutralLength) & 12M & \NeutralTuples & 460 & Pre-specified & Long$-$short: $+\NeutralFinalGap$ (\NeutralFinalGapInterval) \\
Late context switch & 12M & 16 & 820 & Registered & Long$-$short: $+\LateGain$ (\LateGainInterval) \\
\bottomrule
\end{tabular}
\end{table}

\subsection{Registered and pre-specified results}
\label{sec:planned}

\begin{figure}[htbp]
\centering
\includegraphics[width=\linewidth]{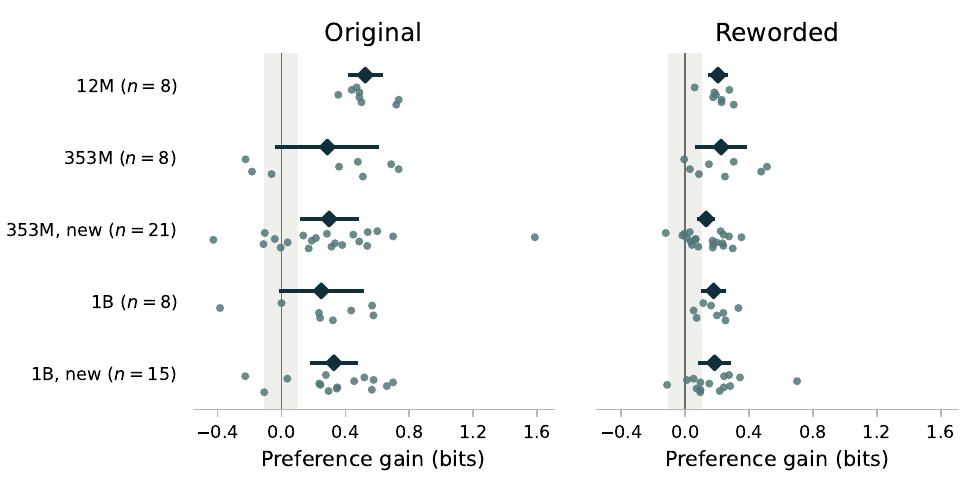}
\caption{Preference gain under context 256 relative to context 64 across the original eight-pair confirmation panels and the independent 353M ($n=\NewPairs{}$) and 1B ($n=\FreshLargePairs{}$) replication panels. Circles show individual pairs, and diamonds and bars show the paired means and marginal 95\% intervals. The shaded band marks $\pm0.1$ bit.}
\label{fig:pairs}
\end{figure}

\paragraph{Original-wording preference.}
All three pilots passed the acquisition check for the original wording, and in confirmation all original and held-out wordings passed the fork check at each size. Both continuations then lost most of their preference relative to the fork: the short arm lost \LostLow--\LostHigh\% of the original-wording margin across sizes and the long arm \LostLongLow--\LostLongHigh\%. In absolute terms, the mean loss of the correct answer rose from \ForkCorrectLow--\ForkCorrectHigh{} bits at the fork to \EndCorrectLow--\EndCorrectHigh{} bits at the end of training, across sizes and arms. At 12M every pair improved, and the lower limit of the paired interval lay above the practical band. Five pairs at 353M and seven at 1B improved, but at both larger sizes the paired intervals include both zero and gains larger than 0.1 bit (Table~\ref{tab:margin} and Figure~\ref{fig:pairs}). Even the clear 12M gain is small beside the loss from the fork: it restores \RecoveredSmall\% of the margin the short arm lost (the point estimates at 353M and 1B, from unresolved gains, are \RecoveredMid\% and \RecoveredLarge\%).

\begin{table}[htbp]
\centering\small
\caption{Mean correct-over-decoy preference in bits per answer. Context lengths label the final checkpoints. Brackets give marginal paired 95\% intervals. Reworded averages held-out forms A and B (Table~\ref{tab:templates}) within each seed.}
\label{tab:margin}
\begin{tabular}{llrrrr}
\toprule
Model & Wording & Fork & Context 64 & Context 256 & Gain [95\% interval] \\
\midrule
12M & Original & 13.11 & 3.34 & 3.86 & $ +0.524\; [0.414, 0.635] $ \\
353M & Original & 19.09 & 4.41 & 4.70 & $ +0.287\; [-0.037, 0.612] $ \\
1B & Original & 21.64 & 4.13 & 4.38 & $ +0.249\; [-0.017, 0.516] $ \\
12M & Reworded & 2.78 & 1.10 & 1.30 & $ +0.205\; [0.143, 0.268] $ \\
353M & Reworded & 3.97 & 1.47 & 1.70 & $ +0.225\; [0.061, 0.388] $ \\
1B & Reworded & 5.44 & 1.55 & 1.73 & $ +0.178\; [0.097, 0.258] $ \\
12M & Form A & 2.93 & 1.07 & 1.26 & $ +0.196\; [0.130, 0.262] $ \\
353M & Form A & 4.18 & 1.46 & 1.70 & $ +0.246\; [0.066, 0.425] $ \\
1B & Form A & 5.82 & 1.63 & 1.85 & $ +0.218\; [0.085, 0.351] $ \\
12M & Form B & 2.63 & 1.13 & 1.35 & $ +0.215\; [0.134, 0.295] $ \\
353M & Form B & 3.76 & 1.49 & 1.69 & $ +0.203\; [0.041, 0.365] $ \\
1B & Form B & 5.06 & 1.46 & 1.60 & $ +0.137\; [0.065, 0.210] $ \\
\bottomrule
\end{tabular}

\end{table}

\paragraph{Correct and decoy losses.}
In the original eight 1B pairs, longer context reduced the correct answer's loss by \LargeCorrect{} bits, but it also reduced loss on another person's answer by \LargeDecoy{} bits. Correct-answer loss therefore gave clear evidence that the target string became more probable, whereas it left uncertain whether the model kept more of its preference for the right person's answer. The difference between the two loss reductions equals the preference gain at each size (Table~\ref{tab:decomposition}); this is an identity of the measurements.

\begin{table}[htbp]
\centering\small
\setlength{\tabcolsep}{4pt}
\caption{Original-wording loss reductions (context 64 minus 256) and preference gains (context 256 minus 64) in bits per answer. Brackets give marginal paired 95\% intervals. The median is a post hoc summary of the eight individual preference gains.}
\label{tab:decomposition}
\begin{tabular}{lrrrr}
\toprule
Model & Correct loss reduction & Decoy loss reduction & Preference gain & Median \\
\midrule
12M & $ +1.867\; [1.644, 2.091] $ & $ +1.343\; [1.157, 1.529] $ & $ +0.524\; [0.414, 0.635] $ & $+0.488$ \\
353M & $ +1.799\; [1.311, 2.287] $ & $ +1.512\; [1.232, 1.792] $ & $ +0.287\; [-0.037, 0.612] $ & $+0.419$ \\
1B & $ +1.891\; [1.430, 2.352] $ & $ +1.642\; [1.194, 2.090] $ & $ +0.249\; [-0.017, 0.516] $ & $+0.282$ \\
\bottomrule
\end{tabular}

\end{table}

\paragraph{Held-out wording and choice accuracy.}
On the pooled held-out wordings, the margin interval stayed above zero at every size, although only the 12M interval cleared the practical band. For each held-out form separately, the margin interval also stayed above zero at every size. Choice accuracy on the original prompts increased on average at all sizes (Table~\ref{tab:choice} in Appendix~\ref{app:more}). Accuracy changes only when a comparison changes winner, whereas the margin also registers changes in confidence when the same answer stays ahead.

\paragraph{History-matched control at 12M.}
Both contrasts were positive (Table~\ref{tab:control}). Replacing filler history with same-document history raised the original-wording margin by \ControlContent{} bits (95\% interval \ControlContentInterval{}). All eight pairs were positive and the whole interval lies above the practical band. This is the control's primary outcome, and it accounts for \ControlContentShare\% of the \ControlTotal{}-bit gain. Adding filler history to the short arm's rows raised the margin by \ControlLayout{} bits (\ControlLayoutInterval{}), with \ControlLayoutPositive{} of the eight pairs positive. Under the registered rules, ``same-document content contributes'' and ``history length contributes'' both hold, and ``history length explains the gain'' does not. The evidence for the filler-history contrast is the weaker of the two, because its interval only just excludes zero. Appendix~\ref{app:control} splits each contrast into correct-answer and decoy losses and gives the held-out wordings and accuracy that the text omits.

\paragraph{History-matched control at 353M.}
At 353M the two contrasts had opposite signs (Table~\ref{tab:control}). Replacing filler history with same-document history raised the original-wording margin by \ControlMidContent{} bits (95\% interval \ControlMidContentInterval{}), and all eight pairs were positive. Adding filler history lowered the margin by \ControlMidLayoutDrop{} bits (interval for the change \ControlMidLayoutInterval{}), and only \ControlMidLayoutPositive{} of the eight pairs was positive. The pre-specified rules read this as ``same-document content contributes'' and ``unrelated context interferes''. The second reading rests on the margin alone: choice accuracy on the original prompts showed no detectable net change (Table~\ref{tab:control}), so the longer filler history lowered the correct answers' average lead without a detectable net increase in errors. Section~\ref{sec:posthoc} shows that winners changed in both directions. The two contrasts sum to the total gain of \ControlMidTotal{} bits (\ControlMidTotalInterval{}). The total is therefore the net of two clear margin effects of opposite sign, whereas at 12M both pointed the same way. With eight pairs its interval includes zero.

The answer losses show where the margin was lost. A longer history of unrelated text lowered correct-answer loss by \ControlMidLayoutCorrect{} bits, but it lowered the decoy's loss by \ControlMidLayoutDecoy{} bits. Both answers became more likely, and the other person's answer gained more. Same-document history lowered the two losses by \ControlMidContentCorrect{} and \ControlMidContentDecoy{} bits, so most of its improvement was specific to the right person. At 12M the filler-history contrast had lowered both losses by nearly equal amounts, which left a small positive margin. In a post hoc comparison matched on facts, streams and unrelated windows, the 353M minus 12M difference was \ControlLayoutSizeDelta{} bits for the filler-history contrast (marginal interval \ControlLayoutSizeInterval{}) and \ControlContentSizeDelta{} bits for the same-document-history contrast (\ControlContentSizeInterval{}).

\paragraph{History-matched control in the original eight 1B pairs.}
The 1B control followed the new 353M pairs reported below. Replacing filler history with same-document history raised the original-wording margin by \ControlLargeContent{} bits (95\% interval \ControlLargeContentInterval{}), with \ControlLargeContentPositive{} of the eight pairs positive (Table~\ref{tab:control}). Under the pre-specified rules, same-document content contributes. The interval is wide, and its lower limit falls within the practical band. Choice accuracy on the original prompts does not detect this gain, whereas accuracy on the held-out wordings does (Appendix~\ref{app:control}). Adding filler history changed the margin by \ControlLargeLayout{} bits (\ControlLargeLayoutInterval{}), with \ControlLargeLayoutPositive{} of the eight pairs positive. That interval includes zero, so neither the contribution rule nor the interference rule holds for the filler-history contrast, and the control does not distinguish its effect from zero at this size. The interval for the total gain in these eight pairs included zero (\ControlLargeTotal{} bits, \ControlLargeTotalInterval{}).

\begin{table}[t]
\centering\footnotesize
\setlength{\tabcolsep}{4pt}
\caption{History-matched control at 12M, 353M (the first eight pairs and the \NewPairs{} new pairs) and 1B (the first eight pairs and the \FreshLargePairs{} new pairs). Same-document history is context 256 minus control, and filler history is control minus context 64. Cells give paired means with marginal 95\% intervals; the first two columns sum to the third. A loss reduction is positive when the first-named arm has the lower loss. The two loss-reduction rows are descriptive and were named in no plan.}
\label{tab:control}
\begin{tabular}{lrrr}
\toprule
 & Same-document history & Filler history & Total \\
Outcome & (256 minus control) & (control minus 64) & (256 minus 64) \\
\midrule
\multicolumn{4}{l}{\emph{12M}} \\
Original preference (bits) & $ +0.392\; [0.309, 0.474] $ & $ +0.133\; [0.003, 0.262] $ & $ +0.524\; [0.414, 0.635] $ \\
Reworded preference (bits) & $ +0.126\; [0.056, 0.197] $ & $ +0.079\; [0.013, 0.145] $ & $ +0.205\; [0.143, 0.268] $ \\
Original accuracy (percentage points) & $ +3.00\; [2.24, 3.77] $ & $ +0.42\; [-1.41, 2.24] $ & $ +3.42\; [2.16, 4.68] $ \\
Correct-answer loss reduction (bits) & $ +0.793\; [0.616, 0.970] $ & $ +1.075\; [0.841, 1.308] $ & $ +1.867\; [1.644, 2.091] $ \\
Decoy loss reduction (bits) & $ +0.401\; [0.254, 0.548] $ & $ +0.942\; [0.738, 1.146] $ & $ +1.343\; [1.157, 1.529] $ \\
\midrule
\multicolumn{4}{l}{\emph{353M}} \\
Original preference (bits) & $ +0.707\; [0.431, 0.983] $ & $ -0.420\; [-0.709, -0.131] $ & $ +0.287\; [-0.037, 0.612] $ \\
Reworded preference (bits) & $ +0.223\; [0.137, 0.309] $ & $ +0.002\; [-0.144, 0.147] $ & $ +0.225\; [0.061, 0.388] $ \\
Original accuracy (percentage points) & $ +2.33\; [0.44, 4.22] $ & $ +0.42\; [-1.69, 2.53] $ & $ +2.75\; [0.79, 4.71] $ \\
Correct-answer loss reduction (bits) & $ +1.124\; [0.713, 1.535] $ & $ +0.675\; [0.203, 1.147] $ & $ +1.799\; [1.311, 2.287] $ \\
Decoy loss reduction (bits) & $ +0.417\; [0.046, 0.788] $ & $ +1.095\; [0.732, 1.458] $ & $ +1.512\; [1.232, 1.792] $ \\
\midrule
\multicolumn{4}{l}{\emph{353M, new pairs}} \\
Original preference (bits) & $ +0.662\; [0.494, 0.830] $ & $ -0.363\; [-0.473, -0.254] $ & $ +0.299\; [0.114, 0.483] $ \\
Reworded preference (bits) & $ +0.211\; [0.154, 0.268] $ & $ -0.080\; [-0.126, -0.034] $ & $ +0.131\; [0.075, 0.187] $ \\
Original accuracy (percentage points) & $ +2.77\; [1.72, 3.83] $ & $ -0.49\; [-1.36, 0.37] $ & $ +2.28\; [1.55, 3.01] $ \\
Correct-answer loss reduction (bits) & $ +1.017\; [0.782, 1.251] $ & $ +0.652\; [0.474, 0.829] $ & $ +1.668\; [1.386, 1.950] $ \\
Decoy loss reduction (bits) & $ +0.354\; [0.185, 0.524] $ & $ +1.015\; [0.875, 1.155] $ & $ +1.369\; [1.170, 1.569] $ \\
\midrule
\multicolumn{4}{l}{\emph{1B}} \\
Original preference (bits) & $ +0.309\; [0.051, 0.567] $ & $ -0.059\; [-0.308, 0.189] $ & $ +0.249\; [-0.017, 0.516] $ \\
Reworded preference (bits) & $ +0.211\; [0.104, 0.319] $ & $ -0.034\; [-0.148, 0.081] $ & $ +0.178\; [0.097, 0.258] $ \\
Original accuracy (percentage points) & $ +0.82\; [-1.46, 3.10] $ & $ +0.49\; [-2.45, 3.43] $ & $ +1.31\; [0.15, 2.47] $ \\
Correct-answer loss reduction (bits) & $ +0.545\; [-0.070, 1.160] $ & $ +1.346\; [0.960, 1.732] $ & $ +1.891\; [1.430, 2.352] $ \\
Decoy loss reduction (bits) & $ +0.236\; [-0.251, 0.724] $ & $ +1.405\; [1.151, 1.660] $ & $ +1.642\; [1.194, 2.090] $ \\
\midrule
\multicolumn{4}{l}{\emph{1B, new pairs}} \\
Original preference (bits) & $ +0.346\; [0.164, 0.529] $ & $ -0.018\; [-0.206, 0.171] $ & $ +0.329\; [0.179, 0.478] $ \\
Reworded preference (bits) & $ +0.165\; [0.077, 0.252] $ & $ +0.019\; [-0.083, 0.121] $ & $ +0.184\; [0.080, 0.287] $ \\
Original accuracy (percentage points) & $ +1.74\; [0.32, 3.17] $ & $ +1.14\; [-0.62, 2.90] $ & $ +2.88\; [1.57, 4.20] $ \\
Correct-answer loss reduction (bits) & $ +0.527\; [0.199, 0.855] $ & $ +1.464\; [1.041, 1.887] $ & $ +1.991\; [1.608, 2.374] $ \\
Decoy loss reduction (bits) & $ +0.181\; [-0.131, 0.492] $ & $ +1.482\; [1.145, 1.819] $ & $ +1.663\; [1.312, 2.014] $ \\
\bottomrule
\end{tabular}

\end{table}

\paragraph{New 353M pairs.}
All \NewPairs{} pairs finished and passed every check, so none was excluded. The original-wording margin was \NewTotal{} bits higher under context 256 than under context 64 (95\% interval \NewTotalInterval{}), with \NewTotalPositive{} of the \NewPairs{} pairs positive (Table~\ref{tab:control}). Under the registered rule, the gain at 353M is confirmed. The interval also lies above the practical band, although its lower limit is close to it. Appendix~\ref{app:extension} gives the gain without the largest pair, a descriptive pool with the first eight, and the held-out wordings and accuracy. Both control findings replicated on the margin. Same-document history raised it by \NewContent{} bits (\NewContentInterval{}) and did so in all \NewPairs{} pairs. Filler history lowered it by \NewLayoutDrop{} bits (interval for the change \NewLayoutInterval{}), with \NewLayoutPositive{} of the \NewPairs{} pairs positive.

\paragraph{Independent 1B replication.}
All \FreshLargePairs{} pairs completed the three continuations (Table~\ref{tab:control} and Figure~\ref{fig:pairs}). Longer context increased the original-wording margin by \FreshLargeGain{} bits per answer (paired 95\% interval \FreshLargeGainInterval{}). The positive lower bound meets the registered criterion for a final gain. Longer context gave the higher margin in \FreshLargeGainPositive{} pairs. Replacing unrelated filler with same-document history raised the margin by \FreshLargeContent{} bits (\FreshLargeContentInterval{}). Adding filler alone gave \FreshLargeFiller{} bits (\FreshLargeFillerInterval{}), leaving its direction unresolved. Correct-answer loss fell by \FreshLargeCorrect{} bits under longer context, and decoy loss fell by \FreshLargeDecoy{} bits. The decoy thus shared about \FreshLargeShared\% of the mean reduction. Two-choice accuracy rose by \FreshLargeAccuracy{} percentage points (\FreshLargeAccuracyInterval{}). Appendix~\ref{app:fresh-large} gives the held-out evaluations.

\subsection{Post hoc analyses of the archived records}
\label{sec:posthoc}

Apart from two-choice accuracy on the original prompts, a planned secondary outcome, we chose the analyses in this subsection after the confirmation, the 353M replication and all three original controls. These analyses use those four panels. Their intervals are marginal, with no adjustment for the number of measures, sizes, contrasts or evaluation steps, and the evaluation windows were chosen after seeing the time course (Appendix~\ref{app:posthoc}).

\paragraph{Other measures.}
The margin is in bits, so it also registers changes in confidence when the same answer stays ahead. Two measures depend on the order of the scores alone: two-choice accuracy on the original prompts, a planned secondary outcome in those panels, and the rank of the correct answer among the group's distinct candidate answers, which we added. A third measure we added, the correct answer's loss after renormalizing over those candidates, does not grow with a margin already won but still depends on scale (Table~\ref{tab:measures}). In the original eight pairs at each of 353M and 1B, the interval for the total margin gain included zero. On all three other measures the total gain has an interval above zero at every size. The rank and the renormalized loss were chosen after the margin results were known, and none of these measures replaces the registered evaluations. The filler-history contrast at 353M has no detectable counterpart on accuracy, rank or renormalized loss in either set of pairs. It did change which answer won, in both directions about equally, so it lowered the average lead with no detectable net change in errors (Appendix~\ref{app:posthoc}). In the original eight 1B pairs, the intervals for the same-document-history contrast included zero for both accuracy and rank on the original prompts. On the pooled held-out wordings, its post hoc accuracy gain is \PostLargeContentRewordedAccuracy{} points (\PostLargeContentRewordedAccuracyInterval{}).

\paragraph{The low-exposure group.}
The archived scores also cover the people seen once, twice or four times during acquisition, the low-exposure group. Correct-answer loss alone cannot show whether the model learned anything person-specific about them. Their correct-answer loss fell under the longer context as well, by \PostSharedShareLow--\PostSharedShareHigh\% of the reduction for the people seen 64 or 128 times at the end of training (Table~\ref{tab:endpoint}), so most of that reduction is shared with the low-exposure group. The excess of the well-learned people over this group was above zero at every size, \PostLargeTotalExcessEnd{} bits at 1B (\PostLargeTotalExcessEndInterval{}). At 1B the comparison with this group places that excess in the filler-history contrast, whereas the margin places the gain in the same-document one, so the two measures disagree at that size.

\paragraph{Time course in the saved logs.}
The training runs read correct-answer loss at \PostReadingSteps{} steps of each continuation, but not the margin. At every size the gap between the arms in that loss was largest within 73 updates of the fork and smaller at the end of training (Figure~\ref{fig:trajectory} and Table~\ref{tab:timecourse} in Appendix~\ref{app:posthoc}).

\subsection{Exploratory replay at 12M}
\label{sec:replay}

After the confirmation, the three original controls and the 353M replication, we trained the \ReplayPairs{} registered 12M pairs again with all three continuations and recorded what the training runs had not: the margin at \ReplaySteps{} steps of each continuation, the training loss and gradient norm at every update, the loss on held-out natural text, and the margin when unrelated text precedes the probe. The replay tests no hypothesis fixed in advance, and its intervals are not adjusted for the number of steps and outcomes examined. Its targets, fork, learning rates, probe evaluations and final scores equal the registered records exactly (Appendix~\ref{app:replay}).

\begin{figure}[htbp]
\centering
\includegraphics[width=\linewidth]{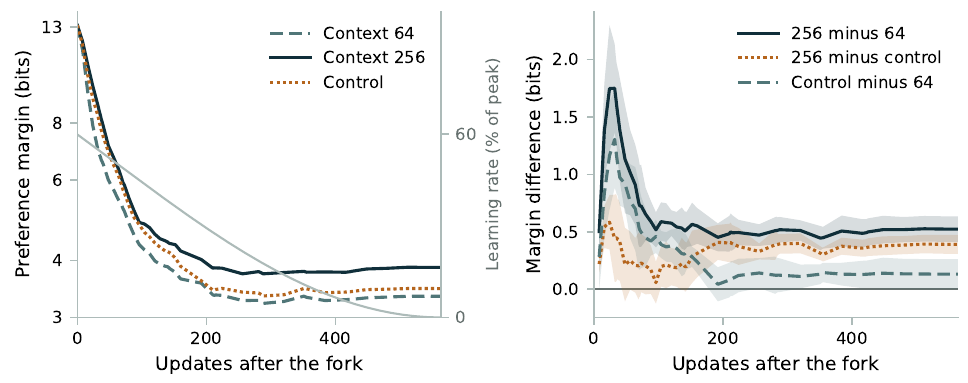}
\caption{Exploratory replay of the eight 12M pairs. Left: each arm's mean original-wording margin over the continuation, on a log scale, with the learning rate in grey. Right: the differences between arms, with marginal 95\% intervals. Total is context 256 minus 64, same-document history is 256 minus control, and filler history is control minus 64.}
\label{fig:replay}
\end{figure}

\paragraph{When the gap appears.}
All three arms lost most of the fork margin of \ReplayForkMargin{} bits, and the lowest observed mean margin for each arm occurred \ReplayFloorLow{} to \ReplayFloorHigh{} updates after the fork, at learning rates ranging from \ReplayFloorRateLow\% to \ReplayFloorRateHigh\% of peak (Figure~\ref{fig:replay}). The total gap between layouts peaked at \ReplayTotalPeak{} bits \ReplayTotalPeakUpdate{} updates after the fork and was down to \ReplayTotalEarly{} bits after \ReplayEarlyUpdate{} updates, close to its final value of \ReplayTotalEnd{}. Its two parts then moved apart. The filler-history gap, \ReplayLayoutPeak{} bits at its peak, fell by \ReplayLayoutFall{} bits (\ReplayLayoutFallInterval{}) between update \ReplayEarlyUpdate{} and the end of training, in every pair. The same-document-history gap was \ReplayContentEarly{} bits at update \ReplayEarlyUpdate{} and grew by \ReplayContentChange{} bits (\ReplayContentChangeInterval{}) to the end of training, in \ReplayContentChangePositive{} of the eight pairs. Across the \ReplayLateReadings{} evaluations in the final \ReplayLateUpdates{} updates, the largest range of a mean gap was \ReplayLateRange{} bits. The largest absolute change from the first to the last of those evaluations was \ReplayLateNet{} bits. The learning rate approached zero over this period.

\paragraph{Where the probe sits.}
Every probe starts at the beginning of the context, where the short arm puts all its targets and four times as many as the other arms. Scoring the final probe after unrelated text moves it away from there (Table~\ref{tab:sweep} in Appendix~\ref{app:replay}). After 32 tokens the same-document-history gap fell to \ReplayNearContent{} bits (\ReplayNearContentInterval{}), about \ReplaySweepShare\% of its value with nothing before the probe. After 192 tokens it reversed, to \ReplayFarContent{} bits (\ReplayFarContentInterval{}): there the control arm, which trained on targets that followed unrelated text, did better than the long arm. The filler-history and total gaps grew with the prefix, to \ReplayFarLayout{} and \ReplayFarTotal{} bits after 192 tokens, but the short arm's margin there was only \ReplayFarShortMargin{} bits. That arm never trained beyond position 63, so this is a collapse outside its training range, not evidence that the other arms retained more.

\subsection{Durability at 12M}
\label{sec:durability}

In a pre-specified follow-up designed after the replay, \DurableTuples{} new 12M seed sets received the acquisition and all three continuations. Each final checkpoint, with its optimizer state, was then continued twice, in 64- and 256-token sequences, for \DurableUpdates{} updates on natural text the run had not read, at a learning rate restarted at \DurableRestartRate\% of peak (Appendix~\ref{app:durability}). The primary outcome is the original-wording margin of the copy continued from the long-context branch minus that from the short-context branch after this common phase, under each layout. Under our pre-specified rules, the gap persists if both intervals stay above zero and is negligible if both fall within $\pm\DurableBound$ bits.

No seed set was excluded. At the end of the first phase the gain was \DurableFirstGap{} bits (95\% interval \DurableFirstGapInterval{}), positive in every seed set. After the common phase the gap was \DurableNarrowGap{} bits (\DurableNarrowGapInterval{}) in 64-token sequences and \DurableWideGap{} bits (\DurableWideGapInterval{}) in 256-token sequences (Table~\ref{tab:durability} and Figure~\ref{fig:durability}). Only the second interval stays above zero, so the direction is unresolved under the rules. The gap is not negligible under them either, because that interval extends past \DurableBound{} bits. The gap fell under both layouts, by \DurableNarrowFall{} bits (\DurableNarrowFallInterval{}) and \DurableWideFall{} bits (\DurableWideFallInterval{}). On the pooled held-out wordings, a secondary outcome, the remaining gap was \DurableNarrowReworded{} bits (\DurableNarrowRewordedInterval{}) and \DurableWideReworded{} bits (\DurableWideRewordedInterval{}). 64-token sequences keep the short-origin copy in the layout it was trained with, and 256-token sequences keep the long-origin copy in its own. Neither layout alone therefore separates a retained advantage from adaptation to a layout.

A second pre-specified follow-up continued \NeutralTuples{} new 12M seed sets (carrying weights and optimizer state under the same restart schedule) in one common sequence length that none of the three arms had trained with, \NeutralLength{} tokens (Appendix~\ref{app:durability}). The first-phase gain was \NeutralFirstGap{} bits (\NeutralFirstGapInterval{}). After the common phase the gap was \NeutralFinalGap{} bits (\NeutralFinalGapInterval{}), positive in \NeutralFinalPositive{} of \NeutralTuples{} seed sets. Under our pre-specified rules, the gap persists and is negligible: its interval stays above zero and falls within $\pm\NeutralBound$ bits. The mean is \NeutralShare\% of the first-phase gain. \NeutralLength{}-token sequences are not equally new to the copies, because the long and filler-history arms had trained positions 64 to 127 and the short arm had not. Against the copy that began from the filler-history arm, which shares the long arm's position experience, the remaining gap was \NeutralContent{} bits (\NeutralContentInterval{}). Most of the final gap thus attenuates under this common \NeutralLength{}-token layout and restart schedule, while a small positive remainder persists.

\subsection{Prefix order and late context extension at 12M}
\label{sec:order-late}

The original same-document comparison changes both the source of the added tokens and their order. To isolate order, we trained two copies of each of 16 new 12M forks on identical targets. One saw the added prefix in its original order and the other saw a permutation of the same tokens, with document markers held in place. Intact order gave the higher original-wording margin in \PrefixPositive{} pairs. The mean advantage was \PrefixOrder{} bits per answer (paired 95\% interval \PrefixOrderInterval{}). The interval includes zero and extends above the registered $+0.10$-bit boundary for a negligible effect. Both the direction and practical size of the order effect remained unresolved in this panel.

A pre-specified repeat on \FillerPairs{} new seed sets added a third arm, in which unrelated filler replaced the added prefix. Intact order beat shuffled order by \FillerOrder{} bits (\FillerOrderInterval{}), in \FillerOrderPositive{} of \FillerPairs{} seed sets. The interval stays above zero, so intact order contributes. It extends past $+0.10$ bits, so the effect cannot be called negligible, although on the pooled held-out wordings it was \FillerReworded{} bits (\FillerRewordedInterval{}). The shuffled prefix still beat filler by \FillerShuffled{} bits (\FillerShuffledInterval{}), against \FillerIntact{} bits (\FillerIntactInterval{}) for the intact prefix. On the unprefixed probe, order thus accounts for about a quarter of the same-document advantage over filler, and most of that advantage survives shuffling. With a matched 64-token unrelated prefix before the test probe (a descriptive evaluation), intact order still beat shuffled order by \FillerOrderMatched{} bits (\FillerOrderMatchedInterval{}), but both same-document arms trailed the filler arm: shuffled minus filler was \FillerShuffledMatched{} bits (\FillerShuffledMatchedInterval{}) and intact minus filler was \FillerIntactMatched{} bits (\FillerIntactMatchedInterval{}). Because only the filler arm trained with unrelated text before its scored blocks, the advantage of same-document history over filler depends on whether the probe is prefixed.

A separate panel of 16 new 12M seed sets tested whether longer context also helped after a late switch. After acquisition at update 460, each model trained in 64-token sequences through update 820. At that fork the models still chose the right person's answer in \LateForkAccuracy\% of comparisons. We then ran the short, long and unrelated-history control arms for the final 204 updates, starting at \LateRate\% of peak learning rate. Long context raised the original-wording margin over short context by \LateGain{} bits per answer (paired 95\% interval \LateGainInterval{}), with \LateGainPositive{} of 16 paired differences positive. Two-choice accuracy rose by \LateAccuracyGain{} percentage points (\LateAccuracyGainInterval{}), a secondary outcome. Same-document history beat unrelated filler in all \LateContentPositive{} pairs, while filler reduced the mean margin relative to short context. The margin no longer fell after this fork. From \LateForkMargin{} bits at the fork, the mean rose by \LateShortChange{} bits in the short arm (\LateShortChangeInterval{}) and by \LateLongChange{} bits in the long arm (\LateLongChangeInterval{}), and the interval for the filler arm's change included zero (\LateControlChangeInterval{}). The late gain is therefore a larger recovery in probe performance rather than a smaller loss. Appendix~\ref{app:order-late} gives the controls, acquisition checks and registered decision rules.

\section{Scope and interpretation}
\label{sec:scope}

We list the limitations in order of how much they threaten the main conclusion.

\paragraph{What the two control contrasts measure.}
The control splits the intervention into two operational contrasts, and neither is a clean estimate of the content or of the length of the history. The filler-history contrast lengthens the history with unrelated text, so it is the effect of a longer history net of any distraction from that text, and a control with a different filler could split the gain differently. In the original panels it is weakly positive at 12M, lowers the margin at 353M in both sets of pairs with no detectable net change in accuracy, and is not distinguishable from zero at 1B, where its interval is wide (\ControlLargeLayoutInterval{} bits). The control does not mark the switch from the unrelated text to the scored block, so the negative contrast at 353M (\ControlMidLayout{} and \NewLayout{} bits) could reflect training on unmarked splices rather than on unrelated context as such. The filler contrast was negative in the late-fork 12M panel, so even at a fixed size its sign varied between schedules. The source of that variation remains open. The same-document-history contrast depends on when and where the probe is read. In the 12M replay it was near zero \ReplayEarlyUpdate{} updates after the fork and emerged later, and it shrank when 32 unrelated tokens preceded the probe and reversed after 192. In the original eight 1B pairs, accuracy detected the same-document advantage only on the held-out wordings. The control evaluations use marginal intervals. Table~\ref{tab:adjusted-endpoints} gives a separate post hoc adjustment across the final margin contrasts and panels. The original 12M and 1B control evaluations each rest on eight pairs, and the three architectures differ in more than parameter count. We designed each control experiment after the results before it were known, and the original 353M and 1B control plans were committed only after their runs (Appendix~\ref{app:plans}).

\paragraph{Delay or retention.}
The registered outcomes are read once, at the end of a schedule that decays to zero. In the 12M replay the gap between layouts was largest soon after the fork, most of it was gone within 100 updates, and the gaps changed little over the final observed evaluations. The durability follow-up then trained 12M final checkpoints further at a restarted learning rate (Section~\ref{sec:durability}): the gap fell under both common layouts and stayed above zero only in 256-token sequences. In a later follow-up with a common layout of \NeutralLength{} tokens it fell to \NeutralShare\% of its first-phase size, with an interval above zero. Both follow-ups used one size and one restart schedule. At 353M and 1B only correct-answer probe loss was logged during training, and no final checkpoint was trained further. At \PostFirstWindow{} updates the intervals for the excess over the low-exposure group included zero, and the mean excess peaked later and ended at about half its peak (Appendix~\ref{app:posthoc}).

\paragraph{Position and boundaries.}
The probe is short and starts at the beginning of the context: a prompt has at most \ProbePromptTokens{} tokens, and a prompt with its candidate answer at most \ProbeSequenceTokens{}. The short arm places all 4,096 targets of each update on positions 0--63, four times as many as the long or control arm, and none beyond. The long and control arms share one position histogram. In the 12M replay the short arm predicted held-out text best with 64 positions of context (Appendix~\ref{app:replay}) and had the lowest margin for a probe in those positions, which is what this objection predicts. Moving the probe does not move the short arm's training, so the design cannot separate what is retained from where the updates land. Separately, the control processes 2.5 times the input positions of the other arms.

\paragraph{Separate architectures with limited precision.}
The within-pair design fixes the target budget, so each architecture is a separate experiment in early training. Width, depth and target tokens per parameter vary across architectures, and the peak learning rate is common, so the larger models are not tuned for their size. Between-seed standard deviations of the gain were \SeedSDMid{} bits at 353M and \SeedSDLarge{} bits at 1B. Detecting a 0.25-bit gain with 80\% power would need about \PairsNeededMid{} and \PairsNeededLarge{} pairs respectively, against eight in the confirmation. These calculations informed the sizes of the independent 353M and 1B panels. At 1B the original eight pairs gave \LargeMargin{} bits (\LargeInterval{}), and the \FreshLargePairs{} new pairs gave \FreshLargeGain{} bits (\FreshLargeGainInterval{}). Both replication panels resolve the direction of the final effect within their respective architectures. Post hoc comparisons between sizes (Appendix~\ref{app:more}) give limited precision.

\paragraph{Training regime.}
The three-size confirmation switched context at about 60\% of peak learning rate. At 12M the gain also appeared when the switch came at \LateRate\% of peak. Delaying the fork gave the models more time to forget before the switch and left fewer updates at lower rates afterwards, and the margin rose after the late fork where it had fallen after the original one (Section~\ref{sec:order-late}). A comparison between the two panels therefore cannot isolate the effect of learning rate. The larger models were tested only at the original fork. All three continuations clip the global gradient norm at 1.0. In the 12M replay clipping acted in at most \ReplayClippedMax\% of any arm's updates, and the arms' training and held-out losses are in Appendix~\ref{app:replay}. At 353M and 1B neither gradient norms nor the registered arms' losses were logged, so we cannot rule out that clipping acted differently on the three layouts there.

\paragraph{What the probe measures.}
Lower loss shared by correct and decoy answers could reflect changes in how the model scores familiar completions; the decomposition and the low-exposure group establish how much of the loss improvement is shared but leave its cause open. The probe uses teacher forcing and compares two fixed strings, so free generation, natural facts and other prompt families remain open tests. The margin covers only the 16 people with 64 or 128 exposures, so it says nothing about facts seen less often. The $\pm0.1$-bit band in the original panels was carried over from the correct-answer loss outcome of the earlier study and is arbitrary on the margin scale, so the labels that depend on it are conventions.

\section{Conclusion}

Using correct-answer loss one could be convinced that longer training context for factual retention is a winner when it is actually slightly more nuanced than this. At all decoder sizes, 12M, 353M and 1B, the majority of the 1.8-2.0 bit reduction in the correct-answer loss is shared with another person's answer. Decoys are found to separate the answer likelihood from person-specific recall. By controlling for decoys, we instead find a smaller but real final gain across all decoder sizes, where same-document history outperforms the unrelated-filler control on the unprefixed probe (though this comparison reverses under a 64-token unrelated test prefix and also varies splice coherence). However, at 12M this advantage attenuates substantially once we train the full training state for longer under a restarted learning rate, falling to \NeutralFinalGap{} bits under a common \NeutralLength{}-token layout. Future work should investigate whether this is memory retention or layout adaptation. Additionally, an open question is whether this scales to training LLMs.

\subsubsection*{Broader Impact Statement}
This work studies factual retention in small and mid-sized LMs using synthetic fictional biographies and public educational web text (FineWeb-Edu). It does not involve human subjects, private data or deployed systems, and we do not foresee direct negative societal impacts beyond general methodological considerations in LM evaluation.

\clearpage
\appendix
\section{Training and probe details}
\label{app:methods}

\begin{table}[htbp]
\centering
\caption{Registered decoder architectures. All runs use the same update and target budgets per training path.}
\label{tab:architectures}
\begin{tabular}{lrrrr}
\toprule
Model & Parameters & Layers & Width & Heads \\
\midrule
12M & 12,009,760 & 23 & 224 & 7 \\
353M & 352,949,216 & 25 & 1,184 & 37 \\
1B & 999,429,600 & 23 & 2,080 & 65 \\
\bottomrule
\end{tabular}
\end{table}

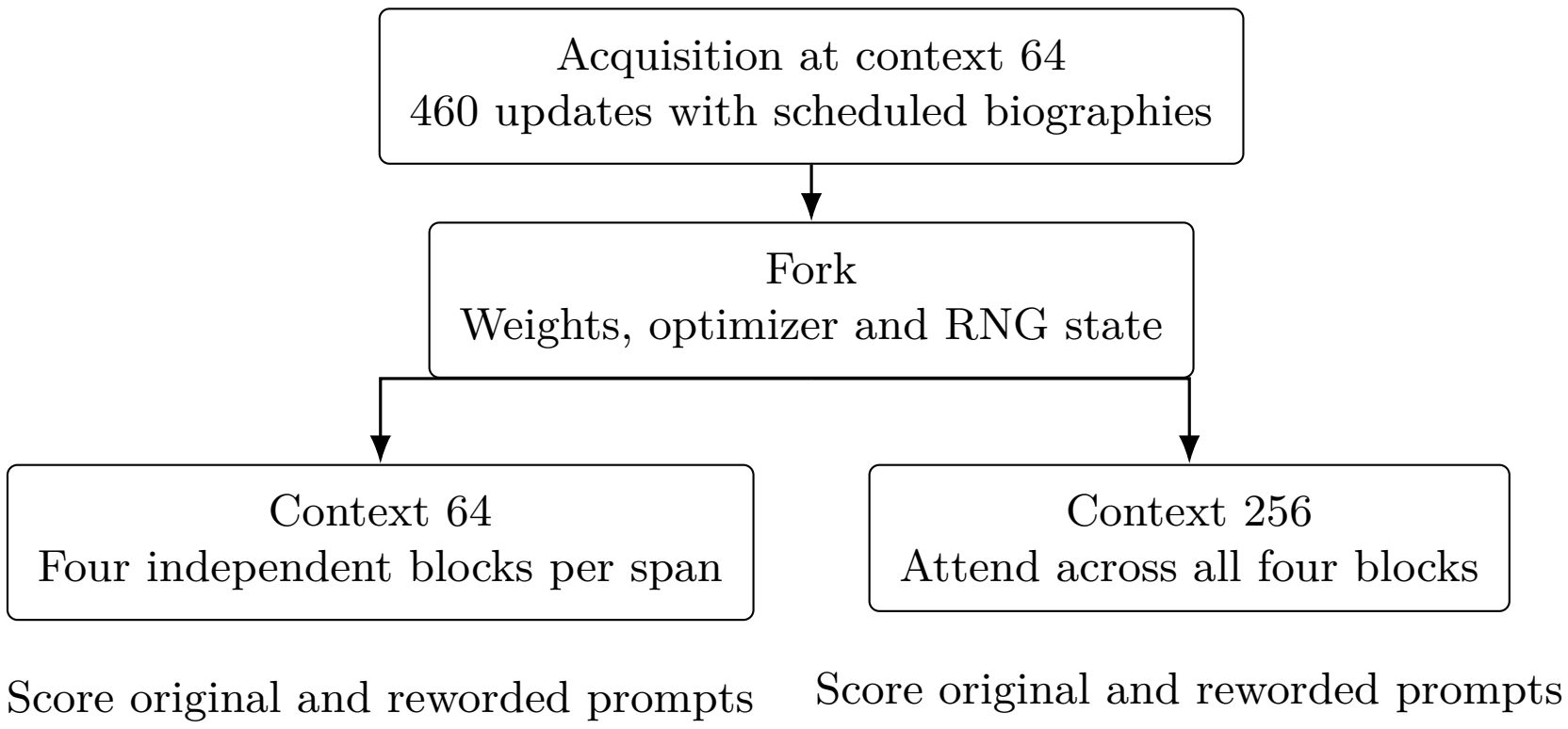
\begin{figure}[htbp]
\centering
\begin{tikzpicture}[
  box/.style={draw, rounded corners=2pt, align=center, inner sep=6pt, minimum height=8mm},
  edge/.style={-{Latex[length=2mm]}, semithick}, font=\small]
\node[box] (acquisition) {Acquisition at context 64\\460 updates with scheduled biographies};
\node[box, below=4mm of acquisition] (fork) {Fork\\Weights, optimizer and RNG state};
\node[box, below left=6mm and 4mm of fork.south] (short)
  {Context 64\\Four independent blocks per span};
\node[box, below right=6mm and 4mm of fork.south] (long)
  {Context 256\\Attend across all four blocks};
\node[below=3mm of short] {Score original and reworded prompts};
\node[below=3mm of long] {Score original and reworded prompts};
\draw[edge] (acquisition) -- (fork);
\draw[edge] (fork.south) -| (short.north);
\draw[edge] (fork.south) -| (long.north);
\end{tikzpicture}
\caption{The two continuations share the same 564 ordered batches with no further biography injection. They differ in which previous positions are visible when predicting each target. The same probe is run at the fork and both endpoints.}
\label{fig:fork}
\end{figure}

\paragraph{Replication and training checks.}
We ran one technical pilot per architecture before confirmation. The pilot seeds are excluded. Confirmation includes every registered pair, with eight pairs per size. Each replicate shares its fact and stream seeds across sizes and uses a distinct initialization at each size. The training run checked both restores against the acquisition probe and compared split attention with an explicit block-causal mask on the first continuation batch. It checked the post-layout input and target hashes against one another and against the saved corpus coordinates for all 13,536 paired updates (55,443,456 target occurrences). The evidence supplement preserves both arms' records for a CPU audit.

\paragraph{Corpus and acquisition batches.}
The corpus uses 12,000 documents (23,024,984 token IDs) from a pinned shuffle of FineWeb-Edu. We fit byte-level BPE on the first 3,000 selected documents and insert a document-start token. Each batch samples uniformly with replacement from eligible starts whose full span lies inside one document. During acquisition, a batch has 64 rows of 65 source tokens, each yielding 64 shifted targets. Continuation batches use 16 rows of 257 source tokens. Span coordinates and the corpus fingerprint are in the evidence release.

\paragraph{Biography injection.}
Each biography consists of five declarative sentences constructed from the original templates in Table~\ref{tab:templates}, the corresponding answer strings and a final period per sentence. For example, a university answer uses the form \texttt{<value> University}, majors use \texttt{<value> studies}, employers use \texttt{<value> Corporation}, and places and years use the bare values. Values are sampled with replacement. A shuffled list of subject occurrences sets the exposure counts. At zero-based updates 204 through 459, equal-sized slices of this list (up to rounding) supply the biographies. The five sentences are independently permuted at each presentation. The tokenization of each sentence uses a leading space before the name and a leading space before the answer. A newline follows each biography. The resulting tokens replace the start of the flattened acquisition batch before shifting, so biographies can straddle row boundaries and the first column of each source row serves only as input. Both arms start from the same fork.

\paragraph{Names and values.}
A name is a first and a last word, each drawn from a pool of \NamePool{} made-up words. A word joins two or three of \NameSyllables{} syllables, may end in a short suffix, and is capitalized. The values are words of the same kind, from pools of \PoolBirthplace{} birthplaces, \PoolUniversity{} universities, \PoolMajor{} fields of study and \PoolEmployer{} employers. Birth years are the \PoolYear{} years from 1900 to 1999. No word appears twice across the pools of one draw. In the released probe panels, a candidate answer has \AnswerTokensLow{} to \AnswerTokensHigh{} tokens (mean \AnswerTokensMean{}), and a prompt with its leading newline has at most \ProbePromptTokens{}.

\paragraph{Optimization.}
Training uses mean next-token cross-entropy and global gradient-norm clipping at 1.0. Muon updates the hidden weight matrices with Nesterov momentum 0.95, five quintic Newton--Schulz iterations and a scale of $0.2\sqrt{\max(d_{\rm in},d_{\rm out})}$ for each projected matrix. The query, key and value matrices are projected separately. Adam updates the remaining parameters with $\beta_1=0.9$, $\beta_2=0.95$ and $\epsilon=10^{-8}$. Both optimizers use zero weight decay. The common learning rate rises linearly to 0.004 over 20 updates before cosine decay toward zero at step 1,024. The confirmation used deterministic FP32 math attention without dropout on an NVIDIA RTX 5090 with PyTorch 2.12.0 and CUDA 13.0.

\paragraph{Probe tokenization and duplicate answers.}
The model receives a newline, then the prompt with its leading space, then the candidate answer with its own leading space. We sum loss over the answer tokens, with no length normalization or end-of-answer token. Each candidate is scored independently under each prompt. The same answer token sequence appears under the original prompt and both held-out prompt forms. When two subjects share an identical token sequence for a relation, the matching excludes an edge between those two subjects. Each valid matching still pairs every subject once, which balances the overall weight of any answer value as truth and as decoy. If a group has no valid matching, scoring fails.

\begin{table}[htbp]
\centering\small
\setlength{\tabcolsep}{4pt}
\caption{All frozen prompt templates. Substitute the person's full name for \texttt{N}. Forms A and B were held out of biography injection.}
\label{tab:templates}
\begin{tabular}{@{}lp{.23\linewidth}p{.29\linewidth}p{.34\linewidth}@{}}
\toprule
Relation & Original & Form A & Form B \\
\midrule
Birthplace & N was born in & N's birthplace was & The place of birth of N was \\
University & N studied at & N attended & The university attended by N was \\
Major & N majored in & N's university major was & The field that N majored in was \\
Employer & N worked for & N was employed by & The employer of N was \\
Birth year & N has birth year & N was born in the year & The year of birth of N was \\
\bottomrule
\end{tabular}
\end{table}

\paragraph{Practical band.}
The protocol carried forward a practical band of $\pm0.1$ bit as a small difference on the full-answer scale. A 0.1-bit increase changes the geometric-mean correct-to-decoy probability ratio by a factor of $2^{0.1}\approx1.072$. The band was first set for the correct-answer loss of the earlier study, as 0.1 bit per fact, and has no separate justification on the margin scale. It is an interpretive convention for this task. Statistical intervals use the registered paired-seed procedure.

\section{How each analysis was planned}
\label{app:plans}

Tables~\ref{tab:plans}--\ref{tab:additional-plans} give the planning record for all experimental panels and subsequent analyses. The order of each plan and its run is known only from the project's version history and from our own record. The supplement carries neither, so the last column lists what a reader can check, and no entry includes that order. Appendices~\ref{app:order-late} and~\ref{app:fresh-large} give additional protocol details for the later registered 12M panels and the independent 1B replication.

\begin{table}[htbp]
\centering\footnotesize
\setlength{\tabcolsep}{4pt}
\caption{Planning record for the registered panels, whose plans were committed before training.}
\label{tab:plans}
\begin{tabular}{@{}*{2}{>{\raggedright\arraybackslash}p{.22\linewidth}}>{\raggedright\arraybackslash}p{.26\linewidth}>{\raggedright\arraybackslash}p{.24\linewidth}@{}}
\toprule
Analysis & Known beforehand & Where the plan was recorded & What the supplement lets a reader check \\
\midrule
Confirmation: 24 pairs, primary and transfer outcomes, accuracy for each wording, practical band & Loss and reciprocal-swap results of the earlier study; one pilot per architecture on excluded seeds & Protocol and configuration, committed before any confirmation pair was trained; registration file committed with the results & The registration's fingerprints match the released protocol, code and corpus manifest; every estimate recomputes from the candidate scores; both arms recorded the same targets \\
\addlinespace
12M control: content contrast (primary), history-length contrast, reading rules; accuracy on the original prompts (secondary) & All confirmation results & Protocol, configuration and driver, committed before any control run; registration file written at the start of the run and committed with the results & Fingerprints match; estimates and reading recompute; control training agrees with both arms \\
\addlinespace
\NewPairs{} new 353M pairs: total gain (primary), two replication contrasts, reading rules; the contrasts on held-out wordings and accuracy (secondary) & All three 353M contrasts on the first eight pairs, and every earlier result & Study plan with seeds, number of pairs, outcomes, rules and exclusion rule, committed before the run; protocol, configuration, driver and registration file committed after it, with the results & Compare the archived study plan with the seeds, outcomes and rules used. Fingerprints match, training is paired and estimates recompute \\
\addlinespace
12M prefix order: 16 fresh pairs, intact minus shuffled margin (primary), direction and $\pm0.10$-bit negligible rules & Confirmation, original controls, 353M replication, replay and 12M durability & Protocol, seed manifest, driver and tests committed before the first GPU run; registration records launch revision and fingerprints & Fingerprints match; paired estimates recompute from candidate scores and agree with the released summary \\
\addlinespace
12M late context switch: 16 fresh tuples, fork at update 820, long minus short margin (primary), filler contrasts and accuracy (secondary) & As for prefix order, whose panel had not finished when this plan was committed & Protocol, seed manifest, driver and tests committed before the first GPU run; registration records launch revision and fingerprints & Fingerprints match; acquisition checks at updates 460 and 820 and paired estimates recompute from candidate scores \\
\addlinespace
\FreshLargePairs{} new 1B pairs: long minus short margin (primary), filler contrasts, accuracy and held-out wordings (secondary) & Original eight 1B pairs (used for power calculation) and all earlier panels & Protocol, seed manifest, driver and tests committed before the first new tuple; registration records launch revision and fingerprints & Fingerprints match; panel membership and paired estimates recompute from candidate scores \\
\bottomrule
\end{tabular}
\end{table}

\begin{table}[htbp]
\centering\footnotesize
\setlength{\tabcolsep}{4pt}
\caption{Planning record for the pre-specified panels, whose protocols were written before training and committed afterwards. The protocols of the 12M prefix-order repeat and of the \NeutralLength{}-position durability stage were fingerprinted at launch and were not committed beforehand.}
\label{tab:prespecified-plans}
\begin{tabular}{@{}*{2}{>{\raggedright\arraybackslash}p{.22\linewidth}}>{\raggedright\arraybackslash}p{.26\linewidth}>{\raggedright\arraybackslash}p{.24\linewidth}@{}}
\toprule
Analysis & Known beforehand & Where the plan was recorded & What the supplement lets a reader check \\
\midrule
353M control: outcomes, rules and secondary outcomes of the 12M stage & Unresolved 353M total; 12M control result & Protocol and registration file, written before the run; protocol, configuration and driver committed after the run had finished & As for 12M, and the grouped computation against the one-pass record of one 12M pair \\
\addlinespace
1B control: outcomes, rules and secondary outcomes of the 12M stage & Unresolved 1B total; both earlier control results; the new 353M pairs & Proposed, with the 353M rules, in the study plan committed before the run; protocol, driver and registration file written before the run and committed after it, with the results & As for 353M; one first-batch record passes only on the relative tolerance \\
\addlinespace
12M durability stage: the gap after the common phase under each layout (primary), direction and size rules; the two control contrasts, held-out wordings and accuracy (secondary) & The confirmation, controls, 353M replication and replay; two pilot runs on other seeds, of which only checks and timings were read & Training plan with the number of tuples, both phases, the restarted schedule, outcomes and rules, committed before the run; seeds, protocol, configuration, driver and tests written before any tuple was trained and committed after the run, with the results; registration file written at the start of the run & Fingerprints match; arms and copies recorded shared targets and rates; each copy starts from its endpoint scores; the common spans are unread text; the summary and readings recompute \\
\addlinespace
12M prefix order with a filler arm: \FillerPairs{} fresh tuples, intact minus shuffled margin (primary) with the direction and $\pm0.10$-bit rules; shuffled minus filler and intact minus filler (secondary) & All earlier panels, including the 16-tuple prefix-order panel, the late context switch and the new 1B pairs; one technical tuple on other seeds, of which only checks and timings were read & Protocol, seed manifest, driver and tests written before the run and fingerprinted in the registration file at launch; not committed before the run & Fingerprints match; paired estimates recompute from candidate scores and agree with the released summary \\
\addlinespace
12M durability in rows of \NeutralLength{}: \NeutralTuples{} fresh tuples, gap after the common phase (primary) with the direction and $\pm\NeutralBound$-bit rules, and its comparison with a quarter of the first-phase gap; the two control contrasts (secondary) & As for the row above & As for the row above & As for the row above \\
\bottomrule
\end{tabular}
\end{table}

\begin{table}[htbp]
\centering\footnotesize
\setlength{\tabcolsep}{4pt}
\caption{Planning record for additional analyses. Descriptive estimates have no decision rule. Post hoc analyses were chosen after the results were known. The exploratory 12M replay had a written protocol and tested no advance hypothesis.}
\label{tab:additional-plans}
\begin{tabular}{@{}*{2}{>{\raggedright\arraybackslash}p{.22\linewidth}}>{\raggedright\arraybackslash}p{.26\linewidth}>{\raggedright\arraybackslash}p{.24\linewidth}@{}}
\toprule
Analysis & Known beforehand & Where the plan was recorded & What the supplement lets a reader check \\
\midrule
\multicolumn{4}{@{}l}{\emph{Descriptive}} \\
Loss-reduction rows of Table~\ref{tab:control}; share of the fork margin lost and recovered; pool of all \PooledPairs{} 353M pairs & The results they summarize & No plan. The plan for the new pairs names the pooled estimate as descriptive only & The numbers recompute from the candidate scores \\
\midrule
\multicolumn{4}{@{}l}{\emph{Post hoc}} \\
The labels \emph{clear} and \emph{unresolved}; median gain; comparisons between sizes and adjusted endpoint contrasts; power calculation; gain without the largest new pair & The results they use & No plan. The confirmation protocol allows descriptive comparisons between sizes; their intervals are ours & The numbers recompute from the candidate scores \\
\addlinespace
Rank and renormalized loss beside the margin; accuracy of the control contrasts on held-out wordings; winner changes; margin by relation (Section~\ref{sec:posthoc}) & The confirmation, original controls and 353M replication & No plan & A script recomputes every number from the released candidate scores \\
\addlinespace
Comparison with the low-exposure group; time course of correct-answer loss; its reading windows and peaks & The confirmation, original controls and 353M replication, and the course itself when the windows were chosen & No plan & The same script recomputes them from the released probe readings \\
\midrule
\multicolumn{4}{@{}l}{\emph{Exploratory}} \\
12M replay: margin through the continuation, prefix sweep, training loss, gradient norm, held-out loss (Section~\ref{sec:replay}) & The confirmation, original controls and 353M replication & Protocol and registration file, written before the run and stating no hypothesis; committed after it, with the results & Fingerprints match; targets, fork, schedule, probe readings and endpoint scores equal the registered records; the summary recomputes from the observations \\
\bottomrule
\end{tabular}
\end{table}

\section{History-matched control}
\label{app:control}

\paragraph{Registration and reading rules.}
The control registration fixes the design, the outcomes and the reading rules. It binds them to fingerprints of the control driver, protocol and configuration, the core training code, the corpus and the confirmation registration. We committed the protocol, configuration and driver after the confirmation results were known and before any control run. The registration file, which holds their fingerprints, was written when the run started and committed with the results. The rules are as follows. (1) Same-document content contributes if the interval for context 256 minus control lies above zero. (2) History length contributes if the interval for control minus context 64 lies above zero. (3) History length explains the gain if (2) holds and the first interval lies inside $\pm0.1$ bit. (4) Unrelated context interferes if the second interval lies below zero. (5) Otherwise the result is unresolved. Rules (1) and (2) can both hold. Both intervals use the original-wording margin and the paired procedure of the confirmation.

The 353M stage has its own protocol and registration, with the same outcomes and rules. Its registration file was written when the run started, before any 353M control update. The file holds fingerprints of the stage's configuration and protocol, of the 12M control driver and the grouped driver described below, and of the core code, the corpus and the confirmation registration. The protocol, configuration and grouped driver were committed to the version history after the run had finished, and the registration file with the results. No commit therefore shows that the plan preceded the result, and the stage is pre-specified, not registered. When we designed this stage we knew that the 353M total gain was unresolved, and we knew the 12M control result. The protocol states both.

The 1B stage is recorded in the same way. Its registration file was written when the run started, and it also holds the fingerprint of the third driver described below. Its protocol, configuration and driver were committed after the run had finished, together with the results. When we designed it we knew the unresolved 1B total, both earlier control results and the results of the \NewPairs{} new 353M pairs. The protocol states them.

The 12M registration had stated that later stages and added pairs would need a registration committed before training. The 353M and 1B stages did not meet that condition, and we report this as a departure from it. A study plan committed before the 1B run proposed that stage with the outcomes and rules of the 353M protocol, conditional on a memory test, but it fixed neither the driver nor the protocol, and we do not count it as a registration. For the \NewPairs{} new pairs, the plan was committed before training but the registration file was not (Appendix~\ref{app:extension}).

\paragraph{Layout and checks.}
Each unrelated window is contiguous text inside a single document other than the span's own. Windows are drawn uniformly over eligible starts with the pair's stream seed plus 7,000,000. Rows are right-padded to 256 positions, and neither unrelated nor padding positions carry loss. The control processes 10,240 input positions per update, against 4,096 in the registered arms, and scores the same 4,096 targets. On the first batch of each pair, the padded computation agreed with an unpadded one in loss and gradients within the tolerances of the mask check, and the history lengths equalled the long arm's. At every one of the 4,512 control updates at each size, the target digest equalled the digest recorded by both registered arms.

\paragraph{Grouped computation at 353M and 1B.}
The padded control batch needs several times the memory of the long arm's batch, which is more than the card holds at 353M. The 353M stage therefore evaluates the control loss in four passes. Pass $k$ holds the 16 rows whose scored block is $B_k$, cut to their real length of $64(k+1)$ positions. Each pass scores 1,024 targets and its loss is divided by four, so the accumulated gradient is that of the mean over the same 4,096 targets. A single global clip and optimizer step follow, as in the other arms. Dropping the padding changes no scored prediction, because the padding follows the scored block and attention is causal. We checked the grouped computation in two ways. Before the 353M run, we repeated the 12M control for one registered pair with the grouped driver. Its 564 training losses differed from those of the one-pass run by at most \GroupedLossDifference{} nats, its endpoint candidate losses by at most \GroupedEndpointDifference{} bits and its preference margins by at most \GroupedMarginDifference{} bits. In addition, on the first batch of every 353M pair, the padded one-pass loss and gradients on the first four spans agreed with the grouped ones within the tolerances of the mask check. The full padded batch could not be compared at that size.

At 1B the last of the four passes, which is as large as a long-arm pass, does not fit in memory while the gradients of the first three are held. The 1B stage therefore runs the passes in the opposite order, largest first. The update is the same sum of four gradients. Only the order of summation differs, and with it the floating-point rounding. We checked this order in the same two ways. Before the 1B run, we repeated the 12M control with the 1B driver. On the validation pair, its training losses differed from those of the one-pass run by at most \LargestFirstLossDifference{} nats, its endpoint candidate losses by at most \LargestFirstEndpointDifference{} bits and its preference margins by at most \LargestFirstMarginDifference{} bits. On the first batch of every 1B pair, the padded one-pass loss and gradients on the first four spans agreed with the grouped ones within the tolerances of the mask check. In one pair the largest gradient difference exceeded the absolute tolerance of $5\times10^{-6}$ and passed on the relative one. The record keeps only the largest absolute difference, so the checker cannot repeat the relative comparison for that pair.

\paragraph{Answer losses at 12M and 1B.}
As a descriptive analysis outside the registered outcomes, the two contrasts act differently on the answer losses at 12M. Filler history lowered correct-answer loss by \ControlLayoutCorrect{} bits and decoy loss by \ControlLayoutDecoy{} bits, so nearly all of its improvement was shared between the two answers. Same-document history lowered them by \ControlContentCorrect{} and \ControlContentDecoy{} bits, so about half of its improvement was specific to the right person. Filler history therefore supplies \ControlLayoutCorrectShare\% of the 12M reduction in correct-answer loss but the smaller part of the preference gain. At 1B, filler history lowered correct-answer loss by \ControlLargeLayoutCorrect{} bits and decoy loss by \ControlLargeLayoutDecoy{} bits, so there too nearly all of its improvement was shared.

\paragraph{Held-out wordings and accuracy.}
At 12M, on the pooled held-out wordings both contrasts were again positive, at \ControlRewordedContent{} bits (\ControlRewordedContentInterval{}) for same-document history and \ControlRewordedLayout{} bits (\ControlRewordedLayoutInterval{}) for filler history. On the original prompts, the gain in choice accuracy came almost entirely from same-document history: \ControlAccuracyContent{} percentage points (\ControlAccuracyContentInterval{}), against \ControlAccuracyLayout{} (\ControlAccuracyLayoutInterval{}) for filler history.

At 353M, on the pooled held-out wordings, same-document history again raised the margin, by \ControlMidRewordedContent{} bits (\ControlMidRewordedContentInterval{}). The filler-history contrast was close to zero there, at \ControlMidRewordedLayout{} bits (\ControlMidRewordedLayoutInterval{}), so we did not detect the lower margin on wordings the model had not been trained on (the new pairs detect a small fall, Appendix~\ref{app:extension}). On the original prompts, choice accuracy rose by \ControlMidAccuracyContent{} percentage points with same-document history (\ControlMidAccuracyContentInterval{}) and changed by \ControlMidAccuracyLayout{} with filler history (\ControlMidAccuracyLayoutInterval{}). The margin fell under the longer filler history, whereas accuracy showed no detectable net change.

At 1B, on the pooled held-out wordings, same-document history raised the margin by \ControlLargeRewordedContent{} bits (\ControlLargeRewordedContentInterval{}), and the filler-history contrast was \ControlLargeRewordedLayout{} bits (\ControlLargeRewordedLayoutInterval{}). On the original prompts, neither contrast showed a detectable change in choice accuracy, at \ControlLargeAccuracyContent{} percentage points for same-document history (\ControlLargeAccuracyContentInterval{}) and \ControlLargeAccuracyLayout{} for filler history (\ControlLargeAccuracyLayoutInterval{}). In a post hoc analysis of accuracy on the pooled held-out wordings, same-document history raised it by \ControlLargeRewordedAccuracyContent{} points (\ControlLargeRewordedAccuracyContentInterval{}) and filler history changed it by \ControlLargeRewordedAccuracyLayout{} (\ControlLargeRewordedAccuracyLayoutInterval{}).

\paragraph{Fork replay.}
We regenerated each fork by replaying acquisition from the registered seeds. In all eight pairs at each size, the replay reproduced the registered fork probe and every recorded fork candidate loss exactly. The replayed checkpoint files were nevertheless not byte-identical to the originals. The protocol records this comparison without requiring it. A diagnostic run after the 12M control explains the difference. The training code saves each checkpoint through a randomly named temporary file, and the PyTorch archive format embeds that name, so no two saves produce the same bytes. Two further replays of one fork gave checkpoints whose weights, optimizer states and random-generator states were identical, while their file hashes differed. Saving one of those states twice under a fixed name gave identical files. The original files were temporary, so they cannot be compared in the same way.

\paragraph{Training loss.}
The control's mean training loss over its final 64 updates was \ControlFinalLoss{} bits per target at 12M (range across pairs \ControlFinalLossRange{}), \ControlMidFinalLoss{} bits at 353M (\ControlMidFinalLossRange{}) and \ControlLargeFinalLoss{} bits at 1B (\ControlLargeFinalLossRange{}). These are training measurements on the control's own inputs, not losses on held-out text, which exist for all three layouts only at 12M. The registered runs did not log the training loss of the short and long arms. The 12M replay logged it for all three arms (Appendix~\ref{app:replay}), and its control losses equal the released ones at every update.

\section{New 353M pairs}
\label{app:extension}

\paragraph{Registration.}
A study plan committed to the version history on 3 December at 18:06 UTC fixed the new pairs before any of them was trained: the number of pairs and its power calculation, the model, fact and stream seeds, the three arms under the unchanged recipe, the primary outcome and its three readings, the two replication outcomes, the secondary outcomes (the same contrasts on the pooled held-out wordings and on accuracy), the descriptive status of the pool of all \PooledPairs{} pairs, and the rule that a failed pair is excluded without replacement. The run started on 4 December at 00:49 UTC, by the first line of its log. Its registration file, written at that moment, repeats the design, outcomes and rules and holds fingerprints of the protocol, the configuration, the four drivers the run uses, the probe, the core code and the corpus. The run required the corpus, core code, probe and scale driver to equal those of the confirmation registration. The detailed protocol, the configuration, the driver and the registration file were committed after the run had finished, together with the results. The plan therefore meets our definition of registered, and the implementation does not. The supplement includes the original study plan in \texttt{plan-03-12-26.md}. The chronology rests on local commit and run times. The archive contains no independent timestamp or version history. The protocol states what was known beforehand, namely the three 353M contrasts on the first eight pairs.

\paragraph{Largest pair and pooled estimate.}
One pair gained \NewLargestGain{} bits, against \NewSecondGain{} for the next largest. It stays in the registered analysis, and as a check made after seeing the data, the mean gain without it is \NewWithoutLargest{} bits (\NewWithoutLargestInterval{}). The first eight 353M pairs keep their registered reading, which is unresolved. As a descriptive estimate only, pooling all \PooledPairs{} pairs gives a gain of \PooledTotal{} bits (\PooledTotalInterval{}), a same-document-history contrast of \PooledContent{} bits (\PooledContentInterval{}) and a filler-history contrast of \PooledLayout{} bits (\PooledLayoutInterval{}). These pooled intervals are not tests, because the first eight pairs had been seen when the new ones were planned.

\paragraph{Held-out wordings and accuracy.}
On the pooled held-out wordings the gain was \NewRewordedTotal{} bits (\NewRewordedTotalInterval{}), the same-document-history contrast \NewRewordedContent{} bits (\NewRewordedContentInterval{}) and the filler-history contrast \NewRewordedLayout{} bits (\NewRewordedLayoutInterval{}), a small fall with an interval that excludes zero. On the original prompts, choice accuracy rose by \NewAccuracyTotal{} percentage points in total (\NewAccuracyTotalInterval{}) and by \NewAccuracyContent{} with same-document history (\NewAccuracyContentInterval{}). Its change with filler history was \NewAccuracyLayout{} points (\NewAccuracyLayoutInterval{}).

\paragraph{Seeds and number of pairs.}
The pairs use model seeds 94000 to 94200, fact seeds 95000 to 95200 and stream seeds 96000 to 96200, in steps of 10. The driver refuses to start if any other configuration in the repository uses one of them, and the checker repeats that test. The number of pairs comes from the power calculation in Section~\ref{sec:scope}. The standard deviation behind it was estimated from eight pairs and is itself uncertain, so \NewPairs{} pairs did not guarantee a resolved result.

\paragraph{Conduct and checks.}
The protocol required every pair to finish before any endpoint score was summarized. A pair that failed a check or met a non-finite gradient would have been recorded and left out of every contrast, with no replacement seed. No pair was excluded. Each pair ran the restore and mask checks of the confirmation and the first-batch comparison of the grouped control. Before the control trained, a replay of acquisition reproduced the fork probe and every fork candidate loss exactly. At all \NewUpdates{} continuation updates, the three arms recorded the same target digest. The control's mean training loss over its final 64 updates was \NewFinalLoss{} bits per target (range across pairs \NewFinalLossRange{}).

\section{Choice accuracy and comparisons between sizes}
\label{app:more}

\begin{table}[htbp]
\centering\small
\caption{Mean two-choice accuracy (percent). Gain is in percentage points with marginal paired 95\% intervals. Chance is 50\%.}
\label{tab:choice}
\begin{tabular}{llrrrr}
\toprule
Model & Wording & Fork & Context 64 & Context 256 & Gain [95\% interval] \\
\midrule
12M & Original & 99.96 & 79.02 & 82.44 & $ +3.42\; [2.16, 4.68] $ \\
353M & Original & 99.96 & 85.20 & 87.95 & $ +2.75\; [0.79, 4.71] $ \\
1B & Original & 99.89 & 80.90 & 82.21 & $ +1.31\; [0.15, 2.47] $ \\
12M & Reworded & 73.68 & 59.45 & 61.10 & $ +1.65\; [0.28, 3.01] $ \\
353M & Reworded & 78.15 & 62.17 & 64.28 & $ +2.11\; [0.84, 3.37] $ \\
1B & Reworded & 83.49 & 61.83 & 63.65 & $ +1.82\; [1.02, 2.61] $ \\
12M & Form A & 74.31 & 58.83 & 60.58 & $ +1.75\; [-0.26, 3.75] $ \\
353M & Form A & 78.65 & 61.92 & 64.18 & $ +2.26\; [1.04, 3.48] $ \\
1B & Form A & 84.58 & 61.98 & 64.86 & $ +2.89\; [1.45, 4.32] $ \\
12M & Form B & 73.05 & 60.06 & 61.61 & $ +1.55\; [0.45, 2.65] $ \\
353M & Form B & 77.64 & 62.43 & 64.39 & $ +1.96\; [0.03, 3.90] $ \\
1B & Form B & 82.39 & 61.69 & 62.43 & $ +0.74\; [-0.55, 2.04] $ \\
\bottomrule
\end{tabular}

\end{table}

\paragraph{Comparisons between sizes.}
In post hoc comparisons matched on facts and streams, the differences in original-wording gains were \SizeDeltaMidSmall{} bits for 353M minus 12M (marginal interval \SizeIntervalMidSmall{}, Bonferroni interval \SizeJointIntervalMidSmall{}), \SizeDeltaLargeMid{} bits for 1B minus 353M (\SizeIntervalLargeMid{}, \SizeJointIntervalLargeMid{}), and \SizeDeltaLargeSmall{} bits for 1B minus 12M (\SizeIntervalLargeSmall{}, \SizeJointIntervalLargeSmall{}). The Bonferroni intervals account for the three pairwise comparisons. Only the 1B minus 12M marginal interval excludes zero, and every Bonferroni interval includes it.

\paragraph{Adjustment across endpoint contrasts.}
For this post hoc analysis we chose one family containing the three original-wording endpoint margin contrasts in each of the four panels then available, including the original eight 1B pairs. The family was fixed before the independent 1B replication. We kept the initial and fresh 353M pairs separate because the decision to run the second panel followed the results of the first. Within each panel we computed the arm differences for each seed pair from the released candidate losses. Table~\ref{tab:adjusted-endpoints} uses the mean and standard error of those paired differences. Both the 12M and fresh 353M total gains remain positive after adjustment. The same-document contrast remains positive at 12M and in both 353M panels. Only the fresh 353M filler-history interval is wholly negative. The other six intervals include zero.

\begin{table}[htbp]
\centering\footnotesize
\setlength{\tabcolsep}{3pt}
\caption{Post hoc simultaneous intervals for endpoint preference on the original wording, in bits per answer. Each cell gives a paired mean and its Bonferroni interval. The family contains all 12 cells. Each uses the two-sided Student critical value $t_{1-0.05/(2\times12),\,n-1}$ for at least 95\% family coverage under the paired $t$ model. The control fills the added history with unrelated text.}
\label{tab:adjusted-endpoints}
\PostAdjustedMarginTable
\end{table}

\section{Post hoc re-analysis}
\label{app:posthoc}

Two-choice accuracy on the original prompts is a planned secondary outcome of every stage, and the confirmation protocol also asks for it on each held-out wording. The larger control protocols name held-out wordings and two-choice accuracy among their secondary outcomes without explicitly specifying their combination. We treat that combination, the additional measures, and the low-exposure and relation analyses as post hoc analyses of the released records. A script in the supplement computes all of it from the released candidate scores and probe readings.

\paragraph{Measures.}
For rank and renormalized loss, a person's candidates are the distinct answer strings of the eight people in the relation and exposure group. Rank is one plus the number of wrong candidates whose loss is below the correct answer's, with a tie counting one half. Every rank in the paper, including those from the 12M replay, uses this definition. For each reciprocal comparison, we subtract its accuracy credit under the second-named arm from its credit under the first. Wins receive one, ties one half and losses zero. We average gains and losses separately with the registered matching weights. An unchanged tie contributes zero to both. For distinct candidate strings with summed losses $L_j$ in bits, renormalized loss is $-\log_2(2^{-L_{\rm correct}}/\sum_j 2^{-L_j})$. These are token-sequence likelihood scores. With no answer terminator, one candidate can be a prefix of another. In \PostEightCandidateShare\% of groups all eight answers are distinct, and no group has fewer than \PostFewestCandidates{}. Accuracy and rank depend only on the order of the losses under each prompt. Renormalized loss does not grow with a margin that is already won, but it depends on scale.

\paragraph{Rank and winner changes.}
The rank of the correct answer improved by \PostSmallTotalRank{} positions at 12M (\PostSmallTotalRankInterval{}), \PostMidTotalRank{} in the first eight 353M pairs (\PostMidTotalRankInterval{}), \PostNewTotalRank{} in the new pairs (\PostNewTotalRankInterval{}) and \PostLargeTotalRank{} at 1B (\PostLargeTotalRankInterval{}). In the new 353M pairs the filler-history contrast changed rank by \PostNewLayoutRank{} (\PostNewLayoutRankInterval{}). There, \PostNewLayoutSwitchLost\% of the weighted comparisons (\PostNewLayoutSwitchLostInterval{}) went from correct under the short arm to wrong under the control, and \PostNewLayoutSwitchGained\% (\PostNewLayoutSwitchGainedInterval{}) the other way, a net change in accuracy of \PostNewLayoutSwitchNet{} points (\PostNewLayoutSwitchNetInterval{}). At 1B, on the original prompts, the same-document-history contrast is \PostLargeContentAccuracy{} points on accuracy (\PostLargeContentAccuracyInterval{}) and \PostLargeContentRank{} on rank (\PostLargeContentRankInterval{}).

\paragraph{Low-exposure group and time course.}
The low-exposure group is the 24 people with one, two or four exposures. Their correct-answer loss alone cannot show whether the model learned anything person-specific about them. Within each pair, the excess is the reduction in correct-answer loss for the 16 people with 64 or 128 exposures minus theirs. The training runs read correct-answer loss at \PostReadingSteps{} steps of each continuation. Table~\ref{tab:timecourse} averages the readings over windows of steps, and the text uses the windows \PostFirstWindow{} and \PostEarlyWindow{} updates after the fork. At \PostFirstWindow{} updates after the fork, the intervals for the excess loss reduction in the well-learned group over the low-exposure group spanned zero in both 353M panels and at 1B. At 1B the early estimate was \PostLargeTotalExcessFirst{} bits (\PostLargeTotalExcessFirstInterval{}). The mean excess at these sizes peaked 73 to 144 updates after the fork and ended at about half its peak. At 1B it peaked at \PostLargeTotalExcessPeak{} bits and ended at \PostLargeTotalExcessEnd{}. At 12M the excess was already present \PostFirstWindow{} updates after the fork and changed little afterwards. We chose the windows and the peaks after seeing the course.

\begin{table}[htbp]
\centering\footnotesize
\setlength{\tabcolsep}{3pt}
\caption{The history-matched control on the registered margin and three other measures, original wording. Accuracy is a planned secondary outcome; rank and normalized loss are post hoc. Context 64 gives the short arm's endpoint level. Each rank improvement or normalized loss reduction subtracts the first-named arm's value from the second's. For same-document history the reference is the control arm. Brackets give marginal paired 95\% intervals.}
\label{tab:measures}
\PostMeasuresTable
\end{table}

\begin{table}[htbp]
\centering\small
\setlength{\tabcolsep}{4pt}
\caption{Post hoc: endpoint reduction in correct-answer loss (bits) for the learned and the low-exposure people, with marginal paired 95\% intervals. The excess is their difference within each pair.}
\label{tab:endpoint}
\PostEndpointTable
\end{table}

\begin{table}[htbp]
\centering\footnotesize
\setlength{\tabcolsep}{3pt}
\caption{Post hoc: reduction in correct-answer loss under context 256 relative to context 64 (bits), averaged over windows of reading steps, for the learned people, the low-exposure people and the excess of the first over the second.}
\label{tab:timecourse}
\PostTimeCourseTable
\end{table}

\begin{figure}[htbp]
\centering
\includegraphics[width=\linewidth]{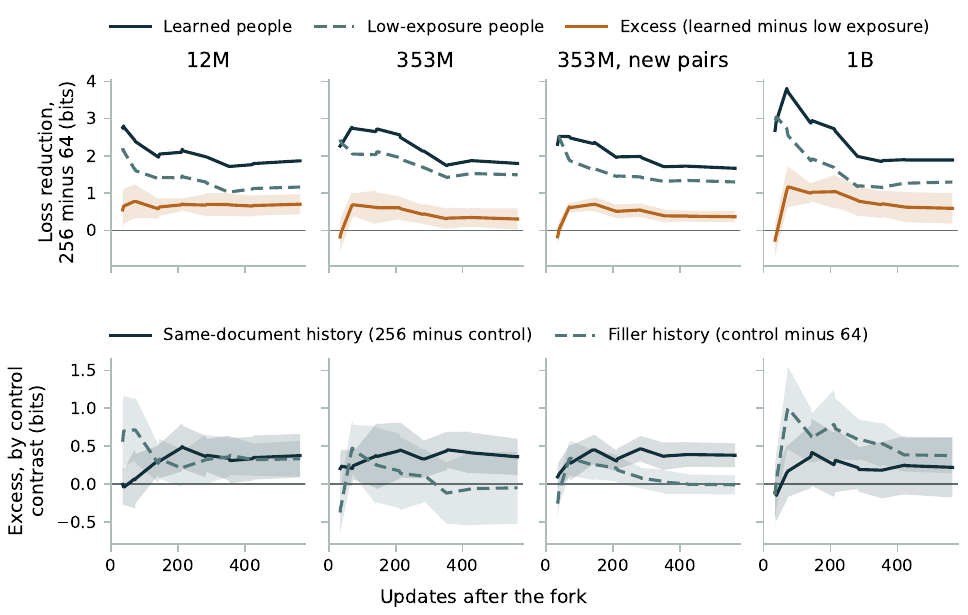}
\caption{Post hoc time course from the released probe readings. Top: reduction in correct-answer loss under context 256 relative to context 64 for the learned and the low-exposure people, and the excess of the first over the second with marginal 95\% intervals. Bottom: the excess split by the control's two contrasts.}
\label{fig:trajectory}
\end{figure}

\begin{table}[htbp]
\centering\small
\setlength{\tabcolsep}{4pt}
\caption{Post hoc: original-wording margin contrasts by relation (bits), with marginal paired 95\% intervals. The last row of each block compares birth year with the mean of the other four relations.}
\label{tab:relations}
\PostRelationsTable
\end{table}

\section{Exploratory replay at 12M}
\label{app:replay}

\paragraph{Design.}
The replay trains the eight registered 12M pairs again: acquisition, then the short, long and control continuations from the same replayed fork, with the registered seeds, spans, unrelated windows, recipe and code. The continuation loops are reimplemented with the same operations in the same order, because the registered loops return no intermediate measurements. The probe is scored for every wording at the fork, at the registered reading steps, every 8 updates for the first 160 updates and every 32 after that, \ReplaySteps{} steps per arm in all. At each of those steps the run also scores 64 spans of 256 targets that the pair never read, with 64 and with 256 positions of context. At the fork and at each endpoint it scores the probe after 0, 32 and 192 tokens of corpus text that the pair never read, with one prefix per prompt across arms, wordings and answers (Table~\ref{tab:sweep}).

\paragraph{Checks.}
At every update the target digest equals the registered arm's. The replayed fork probe and fork scores, the probe at every registered reading step, the endpoint scores of all three arms and the control's training loss at every update equal the registered confirmation and 12M control records. The protocol allowed differences up to $10^{-6}$ bits, and the largest recorded difference is zero. The checker in the supplement rebuilds each pair's records from the released pieces, compares them with the digests the run wrote, repeats these comparisons and recomputes the summary from the observations.

\paragraph{Planning.}
We designed the replay after the confirmation, original controls and 353M replication, and its protocol says so. Its registration file was written when the run started. It holds the fingerprints of the protocol, the configuration, the driver and the drivers it imports, the core code, the corpus and the records the replay is compared with. The protocol, configuration, driver and tests were not committed before the run.

\paragraph{Rank.}
The run's records give the rank of the correct answer as one plus the number of candidate columns with a lower loss, which counts a shared answer once per person who holds it and ignores ties. The paper uses the distinct-string definition of Appendix~\ref{app:posthoc}, recomputed from the released scores. At the endpoint the paper's distinct-string rank and the recorded column rank, respectively, are \ReplayRankShortEnd{} and \ReplayColumnRankShortEnd{} for the short arm, \ReplayRankLongEnd{} and \ReplayColumnRankLongEnd{} for the long arm, and \ReplayRankControlEnd{} and \ReplayColumnRankControlEnd{} for the control.

\paragraph{Training logs.}
On the same targets, the long arm's training loss, averaged over the continuation, was lower than the short arm's in the three blocks that had same-document history before them (\ReplayBlockRestLong{} against \ReplayBlockRestShort{} bits per target), and the control arm's was higher in every block (\ReplayBlockRestControl{} after filler). On held-out text read with 64 positions of context, the short arm had the lowest endpoint loss (\ReplayHeldNarrowShort{} bits, against \ReplayHeldNarrowLong{} and \ReplayHeldNarrowControl{}), and with 256 positions the highest (\ReplayHeldWideShort{}, against \ReplayHeldWideLong{} and \ReplayHeldWideControl{}). The mean gradient norm before clipping was \ReplayNormShort{}, \ReplayNormLong{} and \ReplayNormControl{} in the short, long and control arms, and clipping at 1.0 acted in \ReplayClippedShort\%, \ReplayClippedLong\% and \ReplayClippedControl\% of their updates.

\begin{table}[htbp]
\centering\footnotesize
\setlength{\tabcolsep}{3pt}
\caption{Exploratory: endpoint margin on the original wording after unrelated tokens before the probe (bits). The contrasts give paired means with marginal 95\% intervals over the eight pairs. With no prefix the scores are the registered ones.}
\label{tab:sweep}
\begin{tabular}{rrrrrrrr}
\toprule
Tokens & \multicolumn{4}{c}{Margin (bits)} & Same-document history & Filler history & Total \\
\cmidrule(lr){2-5}
before & Fork & Context 64 & Control & Context 256 & (256 minus control) & (control minus 64) & (256 minus 64) \\
\midrule
0 & 13.11 & 3.34 & 3.47 & 3.86 & $ +0.392\; [0.309, 0.474] $ & $ +0.133\; [0.003, 0.262] $ & $ +0.524\; [0.414, 0.635] $ \\
32 & 7.23 & 2.07 & 2.37 & 2.45 & $ +0.083\; [0.010, 0.156] $ & $ +0.299\; [0.229, 0.369] $ & $ +0.382\; [0.311, 0.453] $ \\
192 & 0.60 & 0.26 & 1.50 & 1.26 & $ -0.238\; [-0.316, -0.160] $ & $ +1.240\; [0.900, 1.580] $ & $ +1.002\; [0.671, 1.334] $ \\
\bottomrule
\end{tabular}

\end{table}

\section{Durability stage at 12M}
\label{app:durability}

\paragraph{Design.}
The stage uses \DurableTuples{} seed tuples at 12M: model seeds 97000 to 97150, fact seeds 98000 to 98150 and stream seeds 99000 to 99150, in steps of 10, which no other configuration uses. Each tuple runs the registered acquisition and then the short, long and control continuations from one fork, with the registered recipe, probe and checks. We call this the first phase. The registered continuation loops return no weights, so the driver repeats their operations in the same order and keeps each arm's endpoint weights, optimizer moments and step counters. In the common phase each endpoint is continued twice, in rows of 64 and in rows of 256 positions, which gives six copies per tuple. All six train on the same \DurableUpdates{} ordered batches of 16 spans of 256 targets, with no biographies. The spans are drawn with the tuple's stream seed plus 10,000,000 from text that the tuple read in no phase or arm, as input or target, in windows that do not overlap. Each copy keeps its optimizer state. The probe is scored at the start of the common phase, at the replay's offsets and at the end, \DurableReadings{} readings per copy.

\paragraph{Learning rate.}
The first phase ends with the rate near zero, so the common phase restarts it. Over common updates 1 to \DurableWarmup{} the rate rises linearly from the last first-phase rate to the rate of the first update after the fork, \DurableRestartRate\% of peak. For updates $t=21$ to \DurableUpdates{} it is $r_{20}[1+\cos(\pi(t-20)/545)]/2$, where $r_{20}$ is the rate at update 20. All six copies use these rates.

\paragraph{Outcomes and rules.}
Intervals are two-sided paired Student $t$ 95\% intervals over the tuples, with no adjustment across layouts or outcomes. The primary outcome is, for each common layout, the original-wording margin of the long-origin copy minus that of the short-origin copy at the end of the common phase. It is reported with the paired difference between layouts. The rules for direction are as follows. (1) The gap persists under both layouts if both lower limits are above zero. (2) It reverses under both layouts if both upper limits are below zero. (3) The layouts give opposite directions if the two intervals exclude zero on opposite sides. (4) Otherwise the direction is unresolved. Two rules for size apply independently of direction. (5) The gap is negligible under both layouts only if both whole intervals lie inside $\pm\DurableBound$ bits, about one quarter of the registered 12M gain. (6) The interval for the final gap minus one quarter of the same tuple's first-phase gap is reported under each layout. The secondary outcomes have intervals and no reading rule: the two control contrasts at the end of the common phase, the change of all three contrasts since its start, the time course, and the same contrasts on the pooled held-out wordings and on two-choice accuracy. The number of tuples came from the between-pair standard deviation of the registered 12M gain, and the protocol states that \DurableTuples{} tuples did not guarantee a resolved result.

\begin{table}[htbp]
\centering\small
\setlength{\tabcolsep}{4pt}
\caption{Pre-specified durability stage at 12M: differences between copies by the arm they came from, at the end of the first phase and after \DurableUpdates{} common updates. Cells give paired means with marginal 95\% intervals over the \DurableTuples{} tuples. The first row is the primary outcome.}
\label{tab:durability}
\begin{tabular}{lrrr}
\toprule
 & End of the & \multicolumn{2}{c}{After the common phase, in rows of} \\
\cmidrule(lr){3-4}
Outcome & first phase & 64 positions & 256 positions \\
\midrule
\multicolumn{4}{l}{\emph{Total (long origin minus short origin)}} \\
Original preference (bits) & $ +0.476\; [0.370, 0.582] $ & $ +0.015\; [-0.028, 0.058] $ & $ +0.134\; [0.071, 0.197] $ \\
Reworded preference (bits) & $ +0.156\; [0.106, 0.205] $ & $ +0.028\; [0.004, 0.051] $ & $ +0.076\; [0.029, 0.122] $ \\
Original accuracy (percentage points) & $ +3.92\; [2.66, 5.18] $ & $ +0.08\; [-0.71, 0.86] $ & $ +1.03\; [0.45, 1.61] $ \\
\midrule
\multicolumn{4}{l}{\emph{Same-document history (long origin minus control origin)}} \\
Original preference (bits) & $ +0.371\; [0.288, 0.454] $ & $ +0.011\; [-0.043, 0.064] $ & $ +0.072\; [-0.007, 0.150] $ \\
\midrule
\multicolumn{4}{l}{\emph{Filler history (control origin minus short origin)}} \\
Original preference (bits) & $ +0.105\; [0.011, 0.200] $ & $ +0.004\; [-0.039, 0.047] $ & $ +0.063\; [0.004, 0.121] $ \\
\bottomrule
\end{tabular}

\end{table}

\begin{figure}[htbp]
\centering
\includegraphics[width=\linewidth]{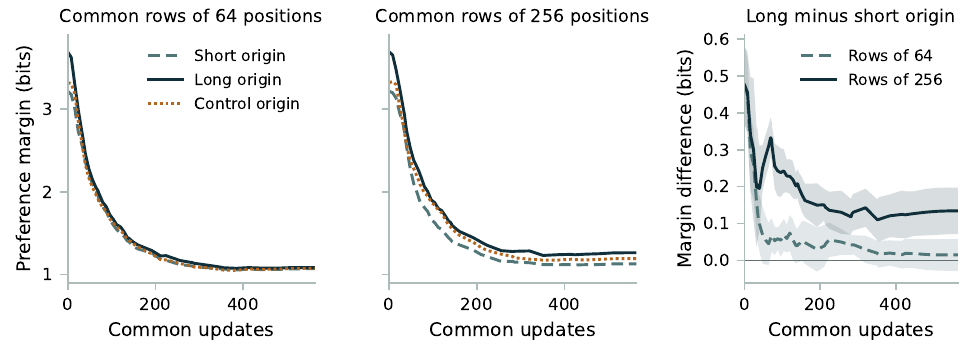}
\caption{Durability stage at 12M. Left and middle: mean original-wording margin of the copies from each first-phase arm through the common phase, in rows of 64 and of 256 positions. Right: the long-origin minus short-origin gap under each layout, with marginal 95\% intervals.}
\label{fig:durability}
\end{figure}

\paragraph{Results.}
No tuple was excluded. At the end of the first phase the gain was \DurableFirstGap{} bits (\DurableFirstGapInterval{}), positive in all \DurableTuples{} tuples. After the common phase the gap was \DurableNarrowGap{} bits (\DurableNarrowGapInterval{}) in rows of 64 positions, positive in \DurableNarrowGapPositive{} tuples, and \DurableWideGap{} bits (\DurableWideGapInterval{}) in rows of 256, positive in \DurableWideGapPositive{} (Table~\ref{tab:durability}). Rule (4) therefore applies: the direction is unresolved, with the 256-position interval above zero. Rule (5) does not hold, because that interval reaches beyond \DurableBound{} bits; the 64-position interval lies inside the bound. The gap in rows of 256 exceeded the gap in rows of 64 by \DurableLayoutDifference{} bits (\DurableLayoutDifferenceInterval{}). Under rule (6), the final gap minus one quarter of the first-phase gap was \DurableNarrowAttenuation{} bits (\DurableNarrowAttenuationInterval{}) in rows of 64 and \DurableWideAttenuation{} bits (\DurableWideAttenuationInterval{}) in rows of 256. The mean final gaps are \DurableNarrowShare\% and \DurableWideShare\% of the mean first-phase gap. The gap fell by \DurableNarrowFall{} bits (\DurableNarrowFallInterval{}) and \DurableWideFall{} bits (\DurableWideFallInterval{}).

Among the secondary outcomes, neither control contrast is resolved in rows of 64 positions. In rows of 256 the filler-history contrast is \DurableWideLayout{} bits (\DurableWideLayoutInterval{}) and the same-document-history contrast \DurableWideContent{} bits (\DurableWideContentInterval{}). On the pooled held-out wordings the gap was \DurableRewordedFirst{} bits (\DurableRewordedFirstInterval{}) at the end of the first phase and \DurableNarrowReworded{} bits (\DurableNarrowRewordedInterval{}) and \DurableWideReworded{} bits (\DurableWideRewordedInterval{}) after the common phase, so both of those intervals lie above zero. Two-choice accuracy on the original prompts differed by \DurableNarrowAccuracy{} percentage points (\DurableNarrowAccuracyInterval{}) in rows of 64 and \DurableWideAccuracy{} (\DurableWideAccuracyInterval{}) in rows of 256, against \DurableAccuracyFirst{} at the end of the first phase. The mean margin of every copy fell through the common phase, from \DurableFirstLow--\DurableFirstHigh{} bits to \DurableEndLow--\DurableEndHigh{} (Figure~\ref{fig:durability}).

\paragraph{What the stage can show.}
The copies carry the whole training state, weights and optimizer moments, so the test is of that state under one restart schedule at one size. In rows of 64 positions the short-origin copy keeps its layout and the other two change theirs. In rows of 256 the long-origin copy keeps its layout and the other two change theirs. A gap under one layout alone may therefore reflect the change of layout, and the absence of a gap under the other may reflect it as well. The direction rules use both layouts for this reason.

\paragraph{Conduct and checks.}
Every tuple was trained before any score was summarized or read. Before the run, the driver replayed the registered pair \texttt{w224-p01} through its first phase. The targets, fork scores, reading-step probes, the endpoint scores of all three arms and the control's training loss equalled the registered records; the protocol allowed differences up to $10^{-6}$ bits and the largest was zero. In every tuple the three arms recorded the same target digest at each first-phase update (\DurableFirstUpdates{} updates in all) and passed the registered first-batch checks. Each restored endpoint reproduced its first-phase candidate losses exactly before it trained, and the six copies recorded the same target digests and rates at all \DurableCommonUpdates{} common updates. Two pilot runs on seeds outside the panel came first, to check the driver and time a tuple: one tuple, and then that tuple and a second after the driver was revised. The second run finished and wrote a summary file. We read only the checks and timings of both runs, and they take no part in any estimate. After the pilots the driver changed in one respect. It had refused to start unless the protocol, configuration, driver and tests were committed, and it now records whether they were. The protocol and the tests were edited to say so, and no training code changed. The replay of the registered pair described above used this final driver.

\paragraph{Planning.}
We designed the stage after the confirmation, original controls, 353M replication and replay, and its protocol says so. A training plan committed to the version history about three and a half hours before the run started fixed the number of tuples, both phases, the restarted learning rate, the primary outcome, the direction and size rules and the secondary outcomes. It did not fix the seeds, and it asked for the protocol, driver and tests to be committed before launch. They were written before any tuple was trained but were not committed first, which is a departure from that plan. The registration file, written when the run started, holds their fingerprints. It also records the repository revision at that moment and that these files were not yet in it. They were committed after the run, with the results. Because the seeds and the implementation were not committed beforehand, we call the stage pre-specified and not registered. The times of the commit and of the run are our own records. The supplement includes the original December 5 plan. Readers can compare its design and rules with the registration. It carries no version history that would establish their dates.

\paragraph{A common layout of \NeutralLength{} positions.}
A later stage repeated the design on \NeutralTuples{} fresh tuples (model seeds 150000 to 150310, fact seeds 151000 to 151310 and stream seeds 152000 to 152310, in steps of 10) and is analyzed alone. The first phase, the common spans, the learning-rate restart and the readings are those above. Each of the three endpoints was continued once, in rows of \NeutralLength{} positions, on the same ordered 4,096 targets per update. By the rules written beforehand, the gap persists if its interval lies above zero and is negligible if the interval lies inside $\pm\NeutralBound$ bits, and the protocol also reports the final gap minus one quarter of the same tuple's first-phase gap. The protocol, seed manifest, driver and tests were written and reviewed before the run, and the registration written at launch holds their fingerprints. They had not been committed to the version history when training began, which departs from the protocol's last paragraph, so we call the stage pre-specified. No entry in the version history predates the run, so that these files preceded training rests on our own record and on those fingerprints. The run was started through a wrapper, included in the supplement, that records the uncommitted state where the launch gate would refuse it. All \NeutralTuples{} tuples completed and none was excluded. The gap fell from \NeutralFirstGap{} bits (\NeutralFirstGapInterval{}) to \NeutralFinalGap{} bits (\NeutralFinalGapInterval{}). The final gap minus one quarter of the first-phase gap was \NeutralExcess{} bits (\NeutralExcessInterval{}), so less than a quarter remained. Under the two rules the gap persists and is negligible. Rows of \NeutralLength{} positions are not equally new to the three origins: the long and control arms trained positions 64 to 127 in the first phase and the short arm did not. The control-origin copy shares the long-origin copy's position experience, and against it the remaining gap was \NeutralContent{} bits (\NeutralContentInterval{}). The control-origin copy ended \NeutralFiller{} bits (\NeutralFillerInterval{}) above the short-origin copy, with an interval that includes zero. Comparisons with the layouts of 64 and 256 positions are descriptive, since the tuples differ.

\section{Tests of prefix order and late context extension}
\label{app:order-late}

For each of the two registered panels we committed the protocol, seed manifest, driver and tests before its first GPU run. Each registration records the launch revision and file fingerprints. The two registered panels use distinct sets of 16 fresh model, biography and stream seed tuples, and all 32 of their production tuples completed. A later pre-specified repeat of the prefix-order panel is described below. Unless a row says otherwise, each estimate in Table~\ref{tab:order-late} uses the original-wording margin, paired within fork, with a two-sided 95\% Student interval across the tuples of its panel. The intervals are marginal.

\begin{table}[htbp]
\centering\small
\caption{Endpoint differences in person-specific margin at 12M, in bits per answer. Positive values favor the first arm named. The first row in each panel is its primary comparison.}
\label{tab:order-late}
\begin{tabular}{@{}lrr@{}}
\toprule
Comparison & Mean & 95\% interval \\
\midrule
\multicolumn{3}{@{}l}{\emph{Prefix order, fork at update 460}} \\
Intact minus shuffled & \PrefixOrder{} & \PrefixOrderInterval{} \\
Same contrast, matched 64-token prefix at test & \PrefixMatched{} & \PrefixMatchedInterval{} \\
Same contrast, pooled held-out wordings & \PrefixReworded{} & \PrefixRewordedInterval{} \\
\midrule
\multicolumn{3}{@{}l}{\emph{Prefix order with a filler arm, \FillerPairs{} tuples, fork at update 460 (pre-specified)}} \\
Intact minus shuffled & \FillerOrder{} & \FillerOrderInterval{} \\
Shuffled minus filler & \FillerShuffled{} & \FillerShuffledInterval{} \\
Intact minus filler & \FillerIntact{} & \FillerIntactInterval{} \\
Intact minus shuffled, pooled held-out wordings & \FillerReworded{} & \FillerRewordedInterval{} \\
Intact minus shuffled, matched 64-token prefix at test & \FillerOrderMatched{} & \FillerOrderMatchedInterval{} \\
Shuffled minus filler, matched 64-token prefix at test & \FillerShuffledMatched{} & \FillerShuffledMatchedInterval{} \\
Intact minus filler, matched 64-token prefix at test & \FillerIntactMatched{} & \FillerIntactMatchedInterval{} \\
\midrule
\multicolumn{3}{@{}l}{\emph{Late context extension, fork at update 820}} \\
Long minus short & \LateGain{} & \LateGainInterval{} \\
Long minus filler & \LateContent{} & \LateContentInterval{} \\
Filler minus short & \LateFiller{} & \LateFillerInterval{} \\
\bottomrule
\end{tabular}
\end{table}

\paragraph{Order of the added history.}
Both arms scored one 64-token block per masked, right-padded row, preceded by 0, 64, 128 or 192 tokens from the same span. The shuffle permuted the added tokens separately for each update, span and block while preserving document markers, the scored block, its targets and their positions. Both arms used the same optimizer state and schedule. A replay of the original pair \texttt{w224-p01} and a separate timing tuple preceded production. The primary probe supplied only the ordinary prompt. The registered rule assigns a direction when the interval excludes zero and calls the effect negligible when the entire interval lies within $\pm0.10$ bits, about one quarter of the original same-document contrast. In the descriptive evaluation with extra text, both arms received the same unused 64-token window before each prompt. Its positive interval describes that probe condition. On the pooled held-out wordings with the ordinary prompt, the contrast was \PrefixReworded{} bits, and its whole interval lies within $\pm0.10$ bits. Both of these readings are descriptive and carry no decision rule.

\paragraph{Repeat with a filler arm.}
The repeat used \FillerPairs{} fresh seed tuples and is analyzed alone. Each fork was continued in three arms on the same scored blocks, targets, rates and optimizer state: the intact and shuffled arms described above, and the history-matched control, whose added prefix is a window from a different document. The protocol kept intact minus shuffled as the primary contrast with the same two rules, and made shuffled minus filler and intact minus filler secondary with the direction rule only. For \FillerPairs{} tuples it gives an expected half-width of 0.033 bits at the spread of the 16-tuple panel. The protocol, seed manifest, driver and tests were written and reviewed before the run, and the registration written at launch holds their fingerprints. They had not been committed to the version history when training began, which departs from the protocol's last paragraph, so we call the stage pre-specified. No entry in the version history predates the run, so that these files preceded training rests on our own record and on those fingerprints. The run was started through a wrapper, included in the supplement, that records the uncommitted state where the launch gate would refuse it. All \FillerPairs{} tuples completed and none was excluded. The three contrasts add up within each tuple, so the shuffled prefix keeps the part of the same-document advantage that order does not explain. With the matched 64-token window before each prompt, the filler arm scored above both of the others on the original wording. It is the only arm trained with unrelated text before its scored blocks, and these matched-prefix readings are descriptive.

\paragraph{Late fork and acquisition.}
Biography exposures ended at update 460. All 360 intervening short-context updates used natural text and the existing cosine schedule. From the fork at update 820 the three arms shared the same targets and rates through update 1,024. At both 460 and 820 we required the lower confidence bounds for margin and choice accuracy to exceed zero and chance (50\%), respectively, and the upper bound for the change in correct-answer loss since initialization to fall below zero. All three panel criteria passed at both readings. At the late fork the mean margin was \LateForkMargin{} bits (\LateForkMarginInterval{}) and accuracy was \LateForkAccuracy\% (\LateForkAccuracyInterval\%). The primary decision used the sign of the long-minus-short interval. The two filler contrasts and the accuracy difference were secondary. At the endpoint the mean margin was \LateShortEnd{}, \LateLongEnd{} and \LateControlEnd{} bits in the short, long and filler arms, so no arm ended below the fork by a detectable amount.

\section{Independent replication at 1B}
\label{app:fresh-large}

The original eight 1B pairs gave a long-minus-short margin of \LargeMargin{} bits per answer (paired 95\% interval \LargeInterval{}). Their paired standard deviation of \SeedSDLarge{} bits gave 80.6\% projected power for a true 0.25-bit gain with \FreshLargePairs{} new tuples under a two-sided paired $t$ test. We committed the protocol, seed manifest, driver and tests before the first new tuple. All \FreshLargePairs{} tuples completed. For each, we restored the same acquisition checkpoint for three 564-update continuations with identical ordered targets and learning rates. The filler arm used the largest-first grouped computation of Appendix~\ref{app:control}.

At update 1,024 we computed each tuple's original-wording margin under each arm, then its long-minus-short difference. The registered estimate is the mean of these differences with a two-sided 95\% Student interval over the fresh tuples (14 degrees of freedom). The same-document and filler-history comparisons use separate marginal intervals. Of the \FreshLargePairs{} tuples, \FreshLargeContentPositive{} favored long context over filler and \FreshLargeFillerPositive{} favored filler over short context. The historical eight pairs informed the sample size and were analyzed separately.

\begin{table}[htbp]
\centering\small
\caption{Independent 1B pairs at the scheduled endpoint. Each entry gives the mean paired difference (context 256 minus 64) and its marginal 95\% interval. The original-wording margin is the primary outcome. The held-out column averages the two paraphrases within each tuple. Loss and margin are in bits per answer.}
\label{tab:fresh-large}
\begin{tabular}{@{}lcc@{}}
\toprule
Measure & Original wording & Held-out wordings \\
\midrule
Preference margin & \FreshLargeGain{} (\FreshLargeGainInterval{}) & \FreshLargeReworded{} (\FreshLargeRewordedInterval{}) \\
Choice accuracy (percentage points) & \FreshLargeAccuracy{} (\FreshLargeAccuracyInterval{}) & \FreshLargeRewordedAccuracy{} (\FreshLargeRewordedAccuracyInterval{}) \\
Correct-answer loss & \FreshLargeLossChange{} (\FreshLargeLossChangeInterval{}) & \FreshLargeRewordedLossChange{} (\FreshLargeRewordedLossChangeInterval{}) \\
\bottomrule
\end{tabular}
\end{table}

The released registration fingerprints the protocol, seed manifest, driver and tests. The paper build verifies those fingerprints, the archived candidate losses and the panel membership. It enumerates the reciprocal comparisons in each tuple to reproduce the margin, loss and accuracy readings in Table~\ref{tab:fresh-large}.

\section{Evidence release and audit instructions}
\label{app:release}

The supplement's README gives the commands to reproduce the tables and audit the records. The registration provides the frozen seeds, recipes, wordings and source, protocol and corpus fingerprints. The score archive contains the fork and endpoint candidate losses. The separate training evidence contains the original per-arm stage files, the acquisition records, ordered span coordinates and completion fingerprints. The discovery summaries in the supplement report the original loss study and its post hoc subject-swap analysis. In that study, with decoders of 0.75M and 2.49M parameters, longer context reduced final correct-answer loss by 1.99 and 1.80 bits per fact. The later reciprocal-swap analysis of the same checkpoints found original-wording preference gains of only 0.321 and 0.330 bits. Because that analysis was post hoc, these values motivated the confirmation and do not enter its estimates. Confirmation used fresh pairs.

On CPU, the score checker enumerates reciprocal matchings independently of the training analysis and checks all 138,240 candidate scores against the released estimates. It verifies the loss decomposition and the median sensitivity summary from the same matrices. The pairing audit checks the registration, all 24 registered pairs, both recorded restore readings, the first-batch mask-equivalence records, the optimizer schedule totals, and the hashes of both arms for every continuation batch. With the prepared corpus, it also regenerates the ordered span coordinates from the stream seeds and reconstructs the serialized input and target hashes.

The records of all three control stages are released in the same form. For each stage, the checker recomputes every control estimate from \ControlScores{} candidate scores, confirms that the fork and both registered endpoints equal those in the confirmation archive, applies the reading rules, and audits the recorded control training against both registered arms. For the 353M and 1B stages it also checks the fingerprints of the grouped drivers and compares each stage's grouped run of the 12M validation pair with the one-pass run.

The records of the \NewPairs{} new 353M pairs are released in the same form, together with the stage files of their short and long arms. Their checker runs the pairing audit on those stage files and confirms that no other configuration uses their seeds. It recomputes every estimate from \NewScores{} candidate scores, applies the reading rules and audits the control training against both arms.

The records of the exploratory 12M replay are released in the same form, with each arm's per-update training loss by block and gradient norm. Their checker verifies the fingerprints and repeats the comparisons with the registered records described in Appendix~\ref{app:replay}. The post hoc re-analysis reads only released files and runs from the unpacked supplement.

The records of the durability stage are released in the same form, with each arm's and copy's per-update training loss and gradient norm and the span coordinates of both phases. Their checker verifies the fingerprints and rebuilds each tuple's records from the released pieces. It checks that the arms and the copies recorded shared targets and rates, that each copy starts from the scores of its first-phase endpoint, and that the common spans touch no text the tuple had read. It recomputes the summary and the readings from \DurableScores{} candidate scores and the recorded readings of each copy.

The CPU checks inspect completed training records. Recomputing the actual restore and mask-equivalence readings, gradients, updates or endpoint predictions requires training replay. The fork and endpoint weights are absent from the release. Recreating those states requires training from the registered seeds, and a bit-exact replay depends on the registered hardware and software.

The supplement also includes the protocols, seeds, drivers, registrations, candidate losses and summaries for the four later 12M panels. The paper build reconstructs the reported paired estimates from the candidate scores and checks them against the released summaries.

\end{document}